\documentclass{article} 
\usepackage{preprint,times}

\usepackage{amsmath,amsfonts,bm}

\def\eqref#1{equation~\ref{#1}}

\def\1{\bm{1}}

\DeclareMathAlphabet{\mathsfit}{\encodingdefault}{\sfdefault}{m}{sl}
\SetMathAlphabet{\mathsfit}{bold}{\encodingdefault}{\sfdefault}{bx}{n}

\usepackage{hyperref}
\usepackage{url}
\usepackage[utf8]{inputenc} 
\usepackage[T1]{fontenc}    
\usepackage{hyperref}       
\usepackage{url}            
\usepackage{booktabs}       
\usepackage{amsfonts}       
\usepackage{nicefrac}       
\usepackage{microtype}      
\usepackage{xcolor}         
\usepackage{amsmath, bm}
\usepackage{wrapfig}
\usepackage{graphicx}
\usepackage{colortbl}
\usepackage{amssymb}
\usepackage[noabbrev,nameinlink,capitalize]{cleveref}
\usepackage{subcaption}
\usepackage{multirow} 

\usepackage{algorithm}
\usepackage{algorithmic}

\usepackage{tikz}
\usepackage{pgfplots}
\pgfplotsset{compat=1.18}

\usetikzlibrary{
    arrows.meta,
    calc,
    decorations.pathreplacing,
    fit,
    positioning,
    shapes.geometric,
    shapes.symbols,
    backgrounds,
    shadows,
    patterns
}

\definecolor{archBlue}{RGB}{70, 130, 180}
\definecolor{archBlueDark}{RGB}{50, 100, 150}
\definecolor{initGreen}{RGB}{46, 139, 87}
\definecolor{initGreenLight}{RGB}{144, 238, 144}
\definecolor{trainOrange}{RGB}{255, 140, 0}
\definecolor{trainOrangeLight}{RGB}{255, 200, 120}
\definecolor{modelPurple}{RGB}{148, 103, 189}
\definecolor{modelPurpleLight}{RGB}{200, 180, 220}
\definecolor{c2wAccent}{RGB}{220, 20, 60}
\definecolor{c2wAccentLight}{RGB}{255, 182, 193}
\definecolor{timeGray}{RGB}{100, 100, 100}

\definecolor{configcolor}{RGB}{65, 105, 225}    
\definecolor{networkcolor}{RGB}{255, 140, 0}    
\definecolor{weightcolor}{RGB}{50, 205, 50}     
\definecolor{losscolor}{RGB}{220, 20, 60}       
\definecolor{gtcolor}{RGB}{128, 0, 128}         

\definecolor{Red}{rgb}{0.768, 0.054, 0.054}
\definecolor{Blue}{rgb}{0.43, 0.65, 0.86}
\definecolor{Green}{rgb}{0,0.4,0.7}
\definecolor{hotpink}{rgb}{1.0, 0.41, 0.71}
\definecolor{brown}{rgb}{0.59, 0.29, 0.0}
\definecolor{darkpastelgreen}{rgb}{0.01, 0.75, 0.24}
\definecolor{celestialblue}{rgb}{0.29, 0.59, 0.82}
\definecolor{ceruleanblue}{rgb}{0.16, 0.32, 0.75}
\definecolor{goldenrod}{rgb}{0.85, 0.65, 0.13}
\definecolor{navyblue}{rgb}{0.0, 0.0, 0.5}
\definecolor{coolgrey}{rgb}{0.55, 0.57, 0.67}
\definecolor{darkseagreen}{rgb}{0.56, 0.74, 0.56}
\definecolor{darkturquoise}{rgb}{0.0, 0.81, 0.82}
\definecolor{berryred}{rgb}{0.79, 0.25, 0.14}
\definecolor{teagreen}{rgb}{0.81,0.94,0.75}
\definecolor{lightgrey}{rgb}{0.5,0.5,0.5}
\definecolor{purple}{rgb}{0.35,0.25,0.55}
\hypersetup{
    colorlinks=true,
    citecolor=teal,
    linkcolor=Red,
    urlcolor=Green,
    }

\usepackage{amsmath}
\usepackage{amssymb}
\usepackage{mathtools}
\usepackage{amsthm}

\usepackage{placeins}
\usepackage[capitalize,noabbrev]{cleveref}

\theoremstyle{plain}

\theoremstyle{definition}

\theoremstyle{remark}

\usepackage{pgfplots,pgfplotstable}
\usepgfplotslibrary{groupplots,fillbetween}
\usetikzlibrary{calc}

\definecolor{flowc}{HTML}{1F63B4}  
\definecolor{mapc}{HTML}{D2462A}   
\definecolor{basec}{HTML}{D2462A}  
\definecolor{randc}{HTML}{8C8C8C}  

\definecolor{dclmrandc}{HTML}{7F7F7F}
\definecolor{dclmcompc}{HTML}{0072B2}
\definecolor{dclmoursc}{HTML}{D55E00}

\usepackage[textsize=tiny]{todonotes}
\usepackage{xspace}
\newcommand{\ours}{C2W\xspace}
\usepackage{needspace}
\newif\ifhighlight
\ifdefined\cleanversion\highlightfalse\else\highlighttrue\fi
\definecolor{revcolor}{RGB}{0,70,200}

\title{Config2Weights: Generating LLM Initializations from Architecture Configurations}

\author{Bedionita Soro$^{*}$ \\
KAIST AI \\
\texttt{sorobedio@kaist.ac.kr} \\
\And
Aoxuan Silvia Zhang$^{*}$ \\
KAIST AI \\
\texttt{aoxuan\_silvia\_zhang@kaist.ac.kr} \\
\AND
Bruno Andreis \\
Department of Engineering Science \\
University of Oxford \\
\texttt{bruno.andreis@eng.ox.ac.uk} \\
\And
Boris Knyazev$^{\dagger}$ \\
Weight Space Labs \\
Universit\'{e} de Montr\'{e}al \\
\texttt{boris.knyazev@umontreal.ca} \\
\AND
Song Chong \\
KAIST AI \\
\texttt{songchong@kaist.ac.kr} \\
\And
Sung Ju Hwang \\
KAIST AI, DeepAuto.ai \\
\texttt{sjhwang82@kaist.ac.kr}
}

\begin{document}

\maketitle

{\renewcommand{\thefootnote}{\fnsymbol{footnote}}
\footnotetext[1]{Equal contribution.}
\footnotetext[2]{Work done while at Samsung AI Lab Montreal.}}

\begin{abstract}
Training large language models (LLMs) from scratch remains prohibitively expensive, motivating growing interest in weight-space generative modeling as a route to direct parameter synthesis. Existing generative approaches, however, are largely confined to small vision models or model-specific, task-conditioned low-rank adapters, while heuristic model expansion methods rely on rigid, architecture-specific transformations. We propose Config2Weights, a generative initialization framework that learns from a collection of pretrained LLM weights to initialize new architectures conditioned on their architectural configuration, together with a task embedding when task information is available. Config2Weights comprises two complementary variants: a direct configuration-to-weight mapping, and a conditional latent flow that operates in the latent space of a pretrained conditional variational autoencoder over model weights. We evaluate Config2Weights on LoRA adapters and full-model weights in both in-distribution and out-of-distribution settings, including unseen architectures and configurations. On held-out Llama models, adapters generated by Config2Weights improve final HellaSwag accuracy over random initialization by up to 12.35 points. On full models, Config2Weights improves early pre-training over random initialization and remains competitive with existing weight-expansion methods. Against learned weight generators, it reaches 115.8--131.0 GPT-2 test perplexity versus 454.3--552.2 for LoGAH in our settings, generates functional policies for eight unseen robotic-policy architectures without fine-tuning, and exceeds Drag-and-Drop LLMs on held-out ARC-Challenge by more than 9 points with a single shared generator.

\end{abstract}

\section{Introduction}
\label{intro}
The capabilities of modern large language models (LLMs) such as PaLM~\citep{palm} and LLaMA~\citep{llama3} rest on large-scale pre-training, in which billions of parameters are optimized over massive text corpora at substantial computational cost. This makes new architectural variants expensive to develop: even modest changes to depth, width, attention structure, or feed-forward dimensions may require restarting pre-training from random initialization, a bottleneck for architecture exploration and model scaling.

One way to reduce this cost is to reuse pre-trained checkpoints. Prior work has explored knowledge distillation~\citep{qinknowledge}, model morphism~\citep{pmlr-v48-wei16}, and function-preserving transformations~\citep{net2net}, and recent expansion strategies~\citep{scaling-smart,baselinealmost} accelerate convergence by mapping a smaller parent model to a larger target through width expansion or layer stacking. These methods improve early optimization but rely on hand-designed structural correspondences, which limits them to targets that follow a rigid parent-child expansion pattern (Table~\ref{tab:model_init}).

In parallel, weight-space generative modeling treats model weights as a data modality and synthesizes parameters directly, through hypernetworks~\citep{texttolora} or diffusion-based generators~\citep{d2nwg}. Existing approaches, however, are demonstrated on small vision models~\citep{peebles2022learninglearngenerativemodels}, modular parameter subsets~\citep{schürholt2024scalableversatileweightspace}, or model-specific low-rank adapters~\citep{liu2026shinescalableincontexthypernetwork,contextmetalorageneration}, and most generate weights for a fixed architecture; LoGAH~\citep{zhou2024logah} and NNiT~\citep{kim2026nnit} handle new architectures but do not learn from heterogeneous pretrained LLM checkpoints. Full transformer checkpoints are harder still: their parameters are high-dimensional, heterogeneous across tensor types, and strongly structured by architectural context.

This raises two questions: \emph{can a generator trained on one set of architectures produce useful weights for an architecture family it has never seen, and can this extend from low-rank adapters to full model weights?} We address them by viewing pre-trained weights not only as the final output of optimization but as samples from an \emph{architecture-conditioned distribution}, which a model zoo allows us to learn. The resulting initialization does not replace pre-training; it places the target model in a more favorable region of weight space before optimization begins, reducing early training inefficiency under a fixed compute budget.

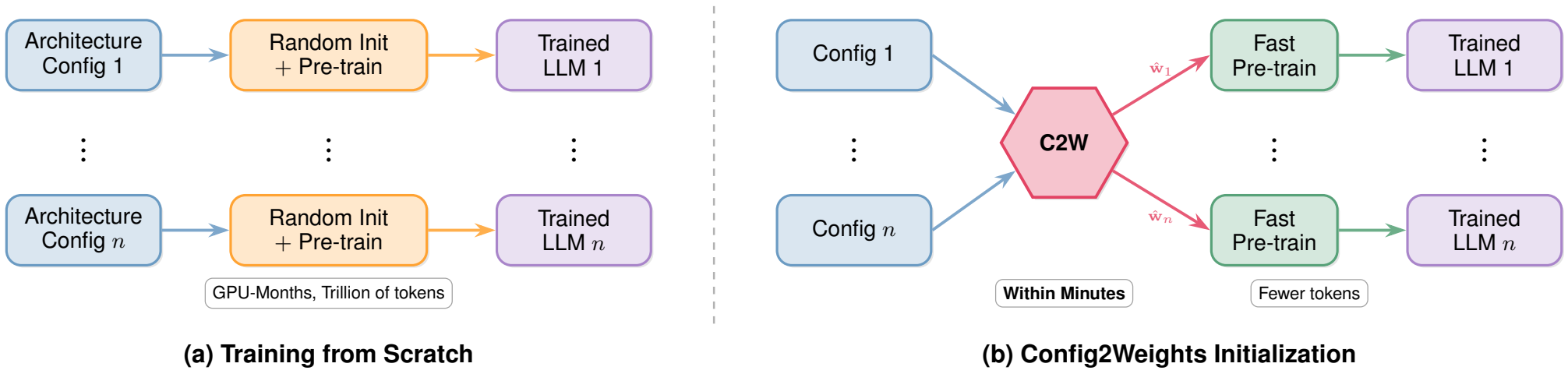
\begin{figure*}[t]
\centering
\resizebox{0.95\textwidth}{!}{%
\begin{tikzpicture}[
    >={Stealth[length=3mm, width=2mm]},
    node distance=1.2cm,
    rbox/.style={
        rectangle, rounded corners=6pt,
        minimum width=2.2cm, minimum height=1cm,
        draw=#1!80, fill=#1!20, line width=1pt,
        font=\small\sffamily, align=center,
        drop shadow={shadow xshift=1pt, shadow yshift=-1pt, opacity=0.2}
    },
    method/.style={
        regular polygon, regular polygon sides=6,
        minimum size=1.8cm,
        draw=#1!80, fill=#1!25, line width=1.2pt,
        font=\small\sffamily\bfseries, align=center,
        drop shadow={shadow xshift=1pt, shadow yshift=-1pt, opacity=0.25}
    },
    flowArrow/.style={->, line width=1.2pt, #1},
    timeBox/.style={
        rectangle, rounded corners=3pt,
        draw=timeGray!60, fill=white,
        font=\scriptsize\sffamily, inner sep=3pt
    },
    sectionLabel/.style={font=\normalsize\sffamily\bfseries}
]

\def\topY{1.5}
\def\midY{0.25}
\def\botY{-1}
\def\captionY{-2.8}  


\node[rbox=archBlue] (arch1) at (-8, \topY) {Architecture\\Config 1};
\node[rbox=trainOrange, minimum width=2.8cm] (train1) at (-4.5, \topY) {Random Init\\$+$ Pre-train};
\node[rbox=modelPurple] (model1) at (-1, \topY) {Trained\\LLM 1};

\node at (-8, \midY) {\Large$\vdots$};
\node at (-4.5, \midY) {\Large$\vdots$};
\node at (-1, \midY) {\Large$\vdots$};

\node[rbox=archBlue] (archN) at (-8, \botY) {Architecture\\Config $n$};
\node[rbox=trainOrange, minimum width=2.8cm] (trainN) at (-4.5, \botY) {Random Init\\$+$ Pre-train};
\node[rbox=modelPurple] (modelN) at (-1, \botY) {Trained\\LLM $n$};

\draw[flowArrow=archBlue!70] (arch1) -- (train1);
\draw[flowArrow=trainOrange!70] (train1) -- (model1);
\draw[flowArrow=archBlue!70] (archN) -- (trainN);
\draw[flowArrow=trainOrange!70] (trainN) -- (modelN);

\node[timeBox] at (-4.5, -1.9) {GPU-Months, Trillion of tokens};

\node[sectionLabel] at (-4.5, \captionY) {(a) Training from Scratch};


\node[rbox=archBlue] (c2wArch1) at (3, \topY) {Config 1};
\node[rbox=initGreen, minimum width=1.8cm] (fast1) at (9, \topY) {Fast\\Pre-train};
\node[rbox=modelPurple] (c2wModel1) at (12, \topY) {Trained\\LLM 1};

\node at (3, \midY) {\Large$\vdots$};
\node at (9, \midY) {\Large$\vdots$};
\node at (12, \midY) {\Large$\vdots$};

\node[rbox=archBlue] (c2wArchN) at (3, \botY) {Config $n$};
\node[rbox=initGreen, minimum width=1.8cm] (fastN) at (9, \botY) {Fast\\Pre-train};
\node[rbox=modelPurple] (c2wModelN) at (12, \botY) {Trained\\LLM $n$};

\node[method=c2wAccent] (c2w) at (6, \midY) {C2W};

\draw[flowArrow=archBlue!70] (c2wArch1.east) -- (c2w.150);
\draw[flowArrow=archBlue!70] (c2wArchN.east) -- (c2w.210);

\draw[flowArrow=c2wAccent!70] (c2w.30) -- node[above, font=\tiny\sffamily, pos=0.5] {$\hat{\mathbf{w}}_1$} (fast1.west);
\draw[flowArrow=c2wAccent!70] (c2w.-30) -- node[below, font=\tiny\sffamily, pos=0.5] {$\hat{\mathbf{w}}_n$} (fastN.west);

\draw[flowArrow=initGreen!70] (fast1) -- (c2wModel1);
\draw[flowArrow=initGreen!70] (fastN) -- (c2wModelN);

\node[timeBox] at (6, -1.9) {\textbf{Within Minutes}};
\node[timeBox] at (9.5, -1.9) {Fewer tokens};

\node[sectionLabel] at (7.5, \captionY) {(b) Config2Weights Initialization};

\draw[dashed, timeGray!50, line width=0.8pt] (1, 2.2) -- (1, -2.4);

\end{tikzpicture}
}
\caption{\textbf{\ours{} vs.\ standard training.}
Standard training initializes each architecture from scratch, whereas \ours{} generates architecture-conditioned initializations to improve fixed-budget pretraining efficiency.}
\label{fig:comparison}
\end{figure*}

We introduce \textbf{Config2Weights} (\ours), a framework for architecture-conditioned generative initialization of decoder-only language models. \ours represents heterogeneous parameter tensors as fixed-size chunks paired with hierarchical structural descriptors, encodes relational structure through a typed architecture graph processed by a relational graph attention network~\citep{rgan}, and learns the configuration-to-weight mapping with two variants: a direct mapping and a conditional latent flow in the latent space of a pretrained conditional variational autoencoder. At inference, only the target architectural specification is required. Our main contributions are:
\begin{itemize}
    \item \textbf{Architecture-conditioned weight generation.} We formulate LLM initialization as conditional generative modeling in weight space and introduce \ours, which generates both LoRA adapters and full-model initializations from architectural configurations.

    \item \textbf{Unified representation of heterogeneous weights.} We develop a chunk-based representation that places parameter tensors of different shapes and semantic roles in a common generation space while preserving architectural and positional context.

    \item \textbf{Evaluation from zero-shot generation to full-model initialization.} Without fine-tuning, one generator produces functional policies for unseen architectures and adapters for held-out tasks, with stronger held-out ARC-Challenge adapters than DnD and parity with RPG. As initializations, generated LoRA adapters transfer to a model family excluded from generator training, generated GPT-2 and Llama weights transfer to targets far larger than the source zoo, and generated full-model weights improve pre-training over random initialization on held-out architectures up to 3B parameters.
\end{itemize}
\section{Related Work}
\textbf{Generative Models as Weight Generators.}
A complementary direction treats model parameters as a data modality and explicitly models their distribution, a paradigm recently formalized under the unified framework of Weight Space Learning (WSL)~\citep{han2026surveyweightspacelearning}. Generative approaches, including Variational Autoencoders (VAE)~\citep{kingma2022autoencodingvariationalbayes}, diffusion models~\citep{yang2024diffusionmodelscomprehensivesurvey}, and flow matching (FM)~\citep{lipman2023flowmatchinggenerativemodeling}, learn stochastic latent distributions over neural network weights, from which parameter tensors can be sampled, potentially conditioned on auxiliary information such as architecture~\citep{peebles2022learninglearngenerativemodels}. These methods define explicit probabilistic models over weight space and support sampling-based initialization.

\textbf{Hypernetworks and Hyper-Representations for Weight Synthesis.}
Hypernetworks~\citep{Ha2016, Chauhan_2024} generate model parameters through auxiliary networks conditioned on external inputs, formulating weight generation as a deterministic mapping rather than a stochastic distribution. While early approaches struggled to scale beyond small networks, recent works have explored context-aware parameter synthesis for LLMs. For instance, SHINE~\citep{liu2026shinescalableincontexthypernetwork} introduces an in-context hypernetwork to generate adapters from task descriptions, while Doc-to-LoRA~\citep{charakorn2026doctoloralearninginstantlyinternalize} maps entire documents to weight space to bypass gradient-based fine-tuning. However, these methods primarily focus on synthesizing low-dimensional parameter subsets or adapters~\citep{texttolora, contextmetalorageneration, lv-etal-2024-hyperlora}. Scaling such deterministic mappings to full, heterogeneous transformer checkpoints remains an open challenge. 

\textbf{Learned Generators and Cross-Architecture Synthesis.}
p-diff~\citep{wang2024pdiff} and RPG~\citep{wang2025rpg} generate weights for a fixed architecture and task; RPG conditions on class labels or checkpoint index and trains one generator per dataset and architecture. Drag-and-Drop LLMs (DnD)~\citep{liang2025dnd} map task prompts to LoRA weights with one generator per domain and backbone. LoGAH~\citep{zhou2024logah} predicts transformer weights for new sizes with graph hypernetworks, and NNiT~\citep{kim2026nnit} generates width-agnostic policies in structurally aligned weight spaces. \ours targets the cross-architecture setting of LoGAH and NNiT, but learns from collections of pretrained weights and conditions on the target configuration.

\textbf{Knowledge Inheritance and Structured Reuse.}
Another line of work accelerates training by reusing or transforming pre-trained weights. Net2Net~\citep{net2net} pioneered function-preserving expansions, followed by progressive growth and structural reuse for Transformers~\citep{bertbypro,progressive2,stagetraining,structgrow,scaling-smart,baselinealmost,composable}. Methods like bert2BERT~\citep{bert2bert}, Knowledge Inheritance~\citep{qinknowledge}, LEMON~\citep{lemon,lemon2}, and latent-space merging approaches~\citep{soro2026lsmerge} align, map, or combine pre-trained models to reduce training cost but require structural correspondence and do not generalize to new architectures.

\textbf{Pre-training of Large-Scale Language Models.}
Scaling laws demonstrate that language model performance improves predictably with increased model size and compute, motivating large-scale pre-training from GPT-2/3~\citep{brown2020} to PaLM~\citep{palm} and LLaMA~\citep{Touvron2023}. Such models require substantial computational resources and multi-petabyte corpora, motivating alternatives to full end-to-end pre-training.
\section{Approach}
\label{sec:approach}
\begin{figure*}
\vspace{-0.25in}
\centering
\includegraphics[width=1\linewidth,]{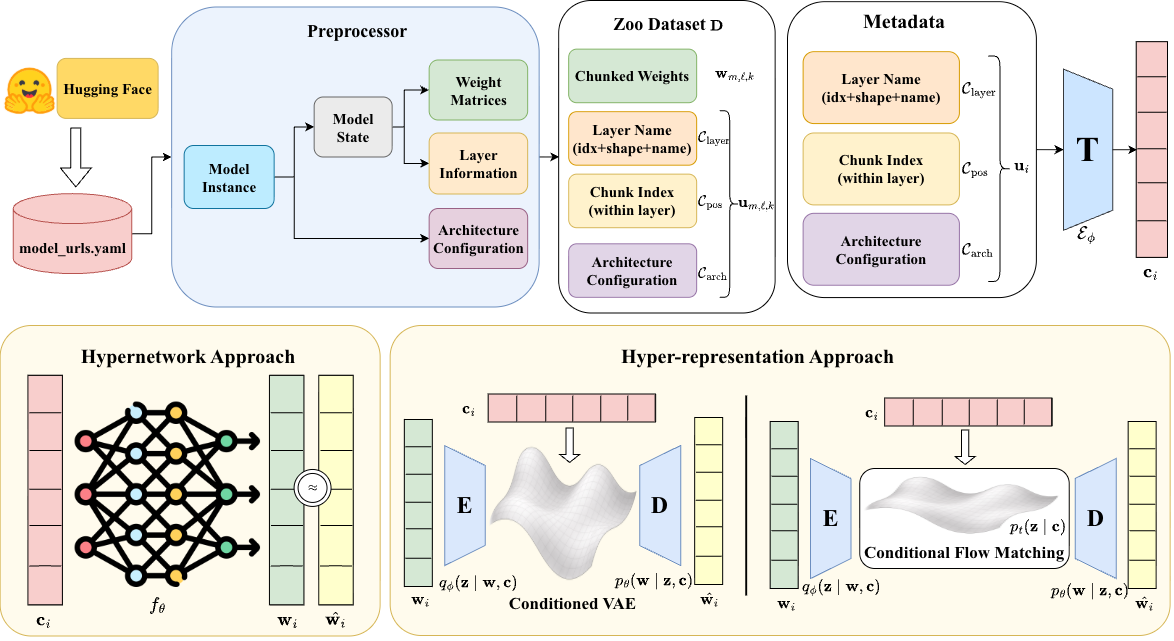}
\caption{\textbf{Overview of the C2W framework.} \textit{(Top)} The preprocessing pipeline extracts weight matrices, layer information, and architecture configuration from pre-trained LLMs sourced via \texttt{model\_urls.yaml}, constructing the Zoo Dataset $\mathcal{D}$ by pairing weight chunks $\mathbf{w}_{m,\ell,k}$ with hierarchical descriptors $(\mathcal{C}_\text{layer}, \mathcal{C}_\text{pos}, \mathcal{C}_\text{arch})$, which are encoded into conditioning embeddings $\mathbf{c}_i$ via $\mathcal{E}_\phi$. \textit{(Bottom)} Conditioned on $\mathbf{c}_i$, we study two variants: \textsc{Mapper}, a deterministic hypernetwork $f_\theta$ that directly regresses weight chunks, and \textsc{Flow}, a conditional VAE with encoder $q_\phi(\mathbf{z}\mid\mathbf{w},\mathbf{c}_i)$ and decoder $p_\theta(\mathbf{w}\mid\mathbf{z},\mathbf{c}_i)$, whose latent distribution is learned with Conditional Flow Matching.}
    \label{fig:concept}
\vspace{-0.15in}
\end{figure*}

\subsection{Problem Definition}
\label{sec:preliminaries}
\begin{table}[t]
\centering
\caption{Overview of knowledge inheritance methods for initializing large language models. The table categorizes methods based on whether they operate on depth, width, data-free distillation, whether they handle multiple architectures, and whether they use architecture conditioning.}
\label{tab:model_init}

\resizebox{\linewidth}{!}{%
    \begin{tabular}{lccccc}
    \toprule
    Method & Depth & Width & Data-Free & Multi-Arch. & Arch. Cond \\
    \midrule
    LEMON~\citep{lemon} & $\checkmark$ & $\checkmark$ & $\checkmark$ & No & No \\
    HyperCloning~\citep{scaling-smart}& $\boldsymbol{\times}$ & $\checkmark$ & $\checkmark$ & No & No \\
    $G_{stack}$~\cite{baselinealmost} & $\checkmark$ & $\checkmark$ & $\checkmark$ & No & No \\
    \midrule
    \ours & $\checkmark$ & $\checkmark$ & $\checkmark$ & Yes & Yes \\
    \bottomrule
    \end{tabular}%
}

\vspace{-0.25in}
\end{table}



Pre-trained weights are often represented as flat high-dimensional vectors, a view that discards the structure induced by the architecture. We instead treat them as a structured data modality whose organization depends on architectural context. Let $\mathcal{D}_{\text{source}} = \{(\mathbf{W}^{(m)}, \mathcal{A}^{(m)})\}_{m=1}^{M}$ be a model zoo, where $\mathbf{W}^{(m)}$ is the complete parameter set of model $m$ and $\mathcal{A}^{(m)}$ its architectural schema. We posit an architecture-conditioned distribution $p(\mathbf{W} \mid \mathcal{A})$ over functional parameterizations and learn a conditional generative model $p_{\theta}(\mathbf{W} \mid \mathcal{A})$ from $\mathcal{D}_{\text{source}}$ that approximates it. For a new or held-out architecture $\mathcal{A}_{\text{new}}$, we sample $\mathbf{W}_{\text{init}} \sim p_{\theta}(\cdot \mid \mathcal{A}_{\text{new}})$ and use it as the starting point for standard training. Each pretrained checkpoint is paired with its metadata, mainly the architecture configuration and, for adapters, task information; these metadata serve as the conditioning labels of its weights. The goal is a more informed initialization than random sampling, which improves early training dynamics under a fixed compute budget (Figure~\ref{fig:concept}).
Unlike knowledge-inheritance and model-growth methods, which require an explicit source-to-target transformation such as depth stacking or width expansion from a specific parent checkpoint, our model conditions directly on the target architecture (Table~\ref{tab:model_init}).

\subsection{Weight Space Representation}
\label{sec:data-preproc}

LLM parameters are organized in tensors of heterogeneous shape, semantics, and scale. We map them to a unified modality in two stages. First, each layer-wise parameter block $\mathbf{W}^{(m)}_\ell$ is flattened via $\operatorname{vec}(\cdot)$ and partitioned into contiguous chunks $\{\mathbf{w}_{m,\ell,k}\}_{k=1}^{S_{m,\ell}}$ of fixed length $K$, with $\mathbf{w}_{m,\ell,k} \in \mathbb{R}^K$ and $S_{m,\ell} = \lceil P_{m,\ell}/K \rceil$; the final chunk is zero-padded if necessary. Second, each chunk is paired with a hierarchical metadata tuple $\mathbf{u}_{m,\ell,k} = (\mathcal{C}_{\text{arch}}, \mathcal{C}_{\text{layer}}, \mathcal{C}_{\text{pos}})$ that preserves its structural identity: $\mathcal{C}_{\text{arch}}$ captures global context (model-wide hyperparameters and qualitative tags), $\mathcal{C}_{\text{layer}}$ the tensor's functional role and original shape, and $\mathcal{C}_{\text{pos}}$ the chunk index $k$ relative to $S_{m,\ell}$, which preserves spatial topology for reconstruction. Indexing all chunks in the zoo by $i$ yields the training set $\mathcal{D}_{\text{chunk}} = \{(\mathbf{w}_i, \mathbf{u}_i)\}_{i=1}^{J}$, which reduces the task to learning $p(\mathbf{w} \mid \mathbf{u})$. For LoRA adapters, $\mathbf{u}$ also includes a learned 512-dimensional task-ID embedding and a text embedding of the task description, so a single generator produces task-specific adapters.

\subsection{Architectural Conditioning}
\label{sec:aligned_representations}

We map each metadata tuple $\mathbf{u}_i$ to a continuous embedding $\mathbf{c}_i \in \mathbb{R}^{d_c}$ aligned with the weight geometry.

\paragraph{Flat conditioning.}
The flat encoder processes each chunk independently: symbolic components (layer types, tags) are encoded by a pre-trained transformer encoder~\citep{zhang2025qwen3embeddingadvancingtext}, numerical components (depth, chunk index) by sinusoidal encodings, and both are concatenated and projected to $\mathbf{c}_i = \mathcal{E}_\phi(\mathbf{u}_i)$. This provides a first-order prior on where a chunk resides in weight space, but it treats each tensor in isolation and ignores relational structure intrinsic to the architecture, for instance that $\mathbf{W}_Q$ and $\mathbf{W}_K$ interact through a shared attention mechanism, or that $\mathbf{W}_{\mathrm{down}}^{(\ell)}$ feeds layer $\ell{+}1$ through the residual stream.

\paragraph{Graph conditioning.}
For larger architectures, we replace the flat encoder with a graph encoder that provides node-level embeddings. For each model we construct a typed relational graph $\mathcal{G} = (V, E, \tau_V, \tau_E)$, where $\tau_V$ and $\tau_E$ assign node and edge types. Nodes correspond to the global model, transformer layers, and non-bias weight tensors; nine edge types encode hierarchical containment, intra-block attention and MLP coupling, cross-depth same-role continuity, and weight tying (Appendix~\ref{app:graph_details}). A relational graph attention network with edge-type-specific key and value projections produces per-node embeddings $\{\mathbf{h}_i\} = \textsc{GraphEnc}_\phi(\mathcal{G})$. The conditioning vector for chunk $k$ of tensor node $i$ is $    \mathbf{c}_{i,k} = \mathrm{MLP}\!\bigl([\,\mathbf{h}_i \;\|\; \mathbf{e}_i^{\mathrm{meta}} \;\|\; \mathbf{p}_k\,]\bigr) \in \mathbb{R}^{d_c},$
where $\mathbf{e}_i^{\mathrm{meta}}$ encodes tensor-level attributes (shape, depth, weight-tying status) and $\mathbf{p}_k$ is a sinusoidal position vector. Because message passing propagates information across structurally adjacent tensors before generation, each $\mathbf{c}_{i,k}$ reflects the full architectural context and captures inter-tensor coherence that the flat encoder does not.

\subsection{Generative Models}
\label{sec:generative_strategies}

Given $\mathbf{c}$, we model $p_\theta(\mathbf{w} \mid \mathbf{c})$ with two variants: a direct configuration-to-weight mapping (\textsc{Mapper}, also denoted Direct), and a conditional latent flow that operates in the latent space of a conditional VAE (\textsc{Flow}, also denoted CFM). \textsc{Mapper} tests whether a configuration can be mapped to its pretrained weights, a correspondence analogous to text--image pairs; \textsc{Flow} explores the latent manifold of pretrained weights to find better functional weights.

\subsubsection{Direct Mapping (\textsc{Mapper})}
\label{sec:direct_mapping}

\textsc{Mapper} (or Direct) is a deterministic conditional estimator. A hypernetwork $f_\theta : \mathbb{R}^{d_c} \to \mathbb{R}^K$ is trained to minimize $    \mathcal{L}_{\mathrm{dir}} = \mathbb{E}_{(\bm{c},\bm{w})} \left[ \|\bm{w} - f_\theta(\bm{c})\|_2^2 + \lambda\bigl(1 - \cos(\bm{w}, f_\theta(\bm{c}))\bigr) \right],$
where the cosine term discourages trivial magnitude matching by encouraging directional alignment. We compare it with \textsc{Flow} by the usefulness of the generated weights.

\subsubsection{Conditional Latent Flow (\textsc{Flow})}
\label{sec:latent_flow}

\textsc{Flow} or CFM proceeds in two stages: a conditional VAE learns a latent representation of weight chunks, and a flow model learns to generate in that latent space.

\paragraph{Conditional VAE.}
A latent variable $\bm{z} \in \mathbb{R}^{d_z}$ ($d_z \ll K$) captures stochastic degrees of freedom not determined by $\mathbf{c}$. An encoder $q_\phi(\bm{z} \mid \bm{w}, \bm{c})$, decoder $p_\theta(\bm{w} \mid \bm{z}, \bm{c})$, and learned conditional prior $p_\psi(\bm{z} \mid \bm{c})$ are trained jointly with a $\beta$-weighted evidence lower bound:
\begin{equation}
    \mathcal{L}_{\mathrm{VAE}} = \mathbb{E}_{(\bm{c},\bm{w})} \Big[ \mathbb{E}_{\bm{z} \sim q_\phi} \, \ell_{\mathrm{rec}}\!\left(\bm{w}, p_\theta(\cdot \mid \bm{z}, \bm{c})\right) + \beta \, D_{\mathrm{KL}}\!\left(q_\phi(\bm{z} \mid \bm{w}, \bm{c}) \,\|\, p_\psi(\bm{z} \mid \bm{c})\right) \Big].
    \label{eq:cvae_elbo}
\end{equation}

\paragraph{Latent--configuration alignment.}
The latent code $\bm{z}$ and the conditioning vector $\bm{c}$ encode complementary information: stochastic weight variation and deterministic architectural structure. We align them in a shared $d$-dimensional space through projection heads $h_w\!:\!\mathbb{R}^{d_z}\!\to\!\mathbb{R}^d$ and $h_c\!:\!\mathbb{R}^{d_c}\!\to\!\mathbb{R}^d$. With $\tilde{\bm{u}}\!=\!h_w(\bm{z})$ and $\tilde{\bm{v}}\!=\!h_c(\bm{c})$, matched pairs in a minibatch of size $B$ are aligned with a symmetric InfoNCE objective:
\begin{equation}
    \mathcal{L}_{\mathrm{NCE}} = -\frac{1}{B}\sum_{i=1}^B \left[ \log\frac{\exp(\mathrm{sim}(\tilde{\bm{u}}_i,\tilde{\bm{v}}_i)/\tau_{temp})}{\textstyle\sum_j \exp(\mathrm{sim}(\tilde{\bm{u}}_i,\tilde{\bm{v}}_j)/\tau_{temp})} + \log\frac{\exp(\mathrm{sim}(\tilde{\bm{v}}_i,\tilde{\bm{u}}_i)/\tau_{temp})}{\textstyle\sum_j \exp(\mathrm{sim}(\tilde{\bm{v}}_i,\tilde{\bm{u}}_j)/\tau_{temp})} \right],
    \label{eq:info-nce}
\end{equation}
where $\mathrm{sim}(\bm{a},\bm{b}) = \bm{a}^\top\bm{b}/(\|\bm{a}\|\|\bm{b}\|)$ and $\tau_{temp} > 0$. To stabilize joint optimization of the contrastive and KL terms, we regularize the cross-correlation of the projected embeddings toward the identity~\citep{barlow}, $\mathcal{L}_{\mathrm{BT}} = \|\mathrm{Corr}(\tilde{U},\tilde{V}) - I\|_F^2$. The full objective is $    \mathcal{L} = \mathcal{L}_{\mathrm{VAE}} + \lambda_{\mathrm{NCE}}\,\mathcal{L}_{\mathrm{NCE}} + \lambda_{\mathrm{BT}}\,\mathcal{L}_{\mathrm{BT}},$
with $(\beta, \lambda_{\mathrm{NCE}}, \lambda_{\mathrm{BT}})$ annealed to prioritize reconstruction early and increase alignment gradually.

\paragraph{Latent flow matching.}
A simple parametric prior $p_\psi$, such as a diagonal Gaussian, only approximates the aggregated posterior induced by pre-trained weights. We therefore learn the latent distribution with Conditional Flow Matching (CFM)~\citep{fmguide}. A vector field $v_\theta: \mathbb{R}^{d_z} \times \mathbb{R}^{d_c} \times [0,1] \to \mathbb{R}^{d_z}$ transports $\bm{z}_0 \sim \mathcal{N}(\bm{0}, \bm{I})$ toward posterior codes $\bm{z}_1 \sim q_\phi(\bm{z} \mid \bm{w}, \bm{c})$ of the trained encoder. Along the linear interpolant $\bm{z}_t = (1{-}t)\bm{z}_0 + t\bm{z}_1$, it regresses the displacement:
\begin{equation}
    \mathcal{L}_{\mathrm{CFM}} = \mathbb{E}_{\bm{c},\,\bm{z}_0,\,\bm{z}_1,\,t} \left[ \left\| v_\theta(\bm{z}_t, \bm{c}, t) - (\bm{z}_1 - \bm{z}_0) \right\|_2^2 \right].
    \label{eq:cfm_loss}
\end{equation}
This design decouples representation learning (CVAE) from generation (flow). The flow network acts as a dynamic hypernetwork: rather than regressing weights directly, it predicts the velocity field that transports noise toward latent regions of pre-trained weight chunks.

\paragraph{Generation.}
At inference, generating weights for a target architecture requires only its metadata $\mathbf{u}$; no pre-trained weights are needed. For each chunk, we compute the conditioning embedding, integrate the learned ODE from noise to a latent code, and decode it into parameter space (Algorithm~\ref{alg:generation}). Noise is sampled independently per chunk, so this is a factorized model $p_\theta(\mathbf{W}\mid\mathcal{A})=\prod_i p_\theta(\mathbf{w}_i\mid\mathbf{c}_i)$; whole-adapter settings generate chunks jointly (Table~\ref{tab:pipelines}).
\section{Experiments}
\label{sec:experiments}

We evaluate \ours in order of increasing difficulty. We first test whether generated weights are functional without any training: policies for unseen architectures (Section~\ref{exp:poc}) and comparisons with learned generators (Section~\ref{exp:zeroshot}). We then use generated weights as initializations: LoRA adapters for a held-out model family (Section~\ref{exp:lora}), size transfer beyond the source zoo (Section~\ref{exp:sizetransfer}), and full LLMs initialized from public checkpoints and from a controlled zoo (Sections~\ref{exp:full} and~\ref{sec:pretrain-init}). Appendix~\ref{app:protocols} lists the setting of each experiment, and Table~\ref{tab:pipelines} its generator pipeline.

\subsection{Proof of Concept: Policies for Unseen Architectures}
\label{exp:poc}
\begin{figure}[!b]
\centering
\begin{tikzpicture}
\begin{groupplot}[
  group style={group size=2 by 1, horizontal sep=1.45cm},
  rebbase, ybar, xtick=data, major x tick style={draw=none},
  height=0.16\textwidth, ymin=0, ymax=105,
  ytick={0,20,40,60,80,100},
  nodes near coords style={font=\tiny},
  legend image code/.code={\draw[#1] (0cm,-0.08cm) rectangle (0.22cm,0.1cm);},
  legend style={font=\scriptsize, draw=none, fill=none,
    /tikz/every even column/.append style={column sep=3pt}},
]
\nextgroupplot[width=0.36\textwidth, bar width=4.4pt, enlarge x limits=0.25,
  title={(a) NNiT zoo, 8 unseen architectures},
  ylabel={Success rate (\%)},
  xticklabels from table={\nnitbars}{task},
  legend to name=nnitleg, legend columns=4]
\addplot[barlogaht] table[x=idx, y=nnitavg] {\nnitbars}; \addlegendentry{NNiT avg.}
\addplot[barflow]   table[x=idx, y=c2wavg]  {\nnitbars}; \addlegendentry{\ours avg.}
\addplot[fill=goldenrod!25, draw=goldenrod!80!black, line width=0.3pt, postaction={pattern=north east lines, pattern color=goldenrod!80!black}]
  table[x=idx, y=nnittop] {\nnitbars}; \addlegendentry{NNiT top-10$^\dagger$}
\addplot[fill=flowc!30, draw=flowc!70!black, line width=0.3pt, postaction={pattern=north east lines, pattern color=flowc!70!black}]
  table[x=idx, y=c2wtop] {\nnitbars}; \addlegendentry{\ours top-10}
\nextgroupplot[width=0.44\textwidth, bar width=5pt, enlarge x limits=0.17,
  title={(b) DnD setting, held-out tasks},
  ylabel={Score (\%)}, ymax=80, ytick={0,20,40,60,80},
  xticklabels from table={\dndbars}{metric},
  error bars/y dir=both, error bars/y explicit,
  error bars/error bar style={line width=0.4pt, black!70},
  error bars/error mark options={rotate=90, mark size=1.2pt, line width=0.4pt, black!70},
  legend to name=dndleg, legend columns=3]
\addplot[barlogaht] table[x=idx, y=dnd,    y error=dndsd]    {\dndbars}; \addlegendentry{DnD}
\addplot[barmapper] table[x=idx, y=mapper, y error=mappersd] {\dndbars}; \addlegendentry{\ours \textsc{Mapper}}
\addplot[barflow]   table[x=idx, y=flow,   y error=flowsd]   {\dndbars}; \addlegendentry{\ours \textsc{Flow}}
\end{groupplot}
\node[anchor=north] at ($(group c1r1.south)+(0,-0.42cm)$) {\pgfplotslegendfromname{nnitleg}};
\node[anchor=north] at ($(group c2r1.south)+(0,-0.42cm)$) {\pgfplotslegendfromname{dndleg}};
\end{tikzpicture}
\caption{\textbf{Generation without fine-tuning.} (a) Success rate of generated policies on eight NNiT architectures held out from generator training; \ours uses one task-conditioned generator for all three tasks; NNiT avg.: our local reproduction; $^\dagger$published NNiT, top-10 only (not comparable to all-policy averages). (b) Tasks held out from generator training on Qwen2.5-0.5B/1.5B, mean $\pm$ SD over 10 generated adapters; DnD uses three generators, \ours one generator for both backbones and all domains. HumanEval (HE) uses $c{=}{-}3$, selected on HumanEval. Values in Tables~\ref{tab:app-nnit} and~\ref{tab:app-dnd}.}
\label{fig:learned-gen}
\end{figure}
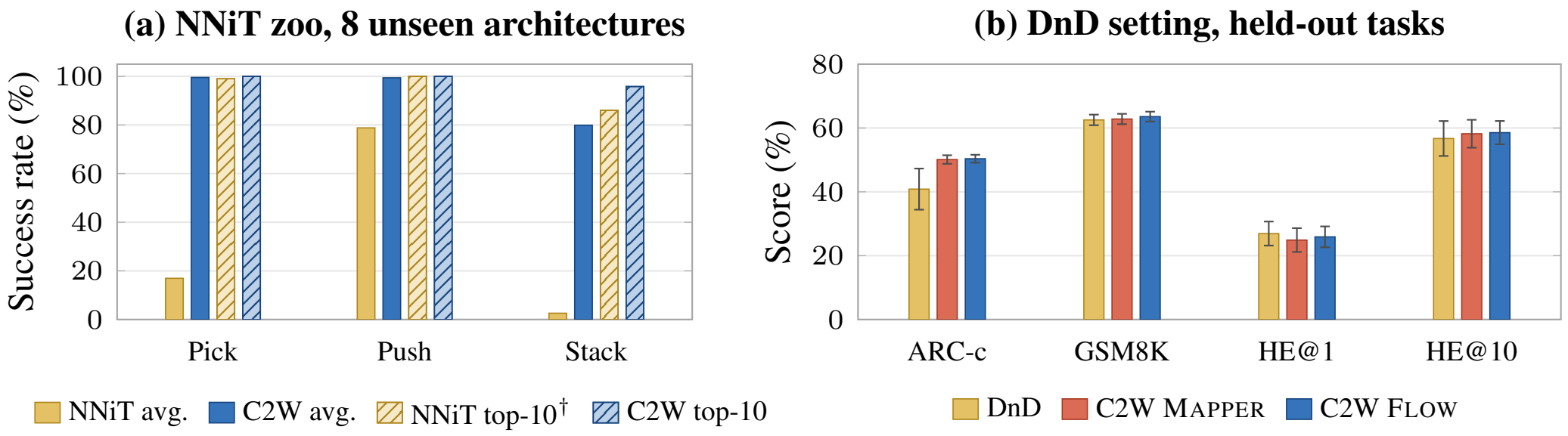

The NNiT zoo~\citep{kim2026nnit} contains up to 100 trained policies for each of 81 architectures on three ManiSkill tasks (PickCube, PushCube, StackCubeEasy). Eight architectures (1,928--10,040 parameters) are excluded from generator training. A single task-conditioned \ours generator, trained jointly on all three tasks, generates policies for them that we evaluate without fine-tuning. They reach 99.55\%, 99.40\%, and 79.90\% average success (Figure~\ref{fig:learned-gen}a). Our local NNiT reproduction reaches 16.95\%, 78.80\%, and 2.60\% but underperforms the published implementation, so we claim no controlled superiority over NNiT. One generator thus produces functional weights for unseen architectures beyond language. We report the best of 32 generator settings, a shared layer-pooled \textsc{Mapper} (Appendix~\ref{app:rebuttal-nnit}).

\input{data/rebuttal_data}
\input{data/rebuttal_macros}

\subsection{Zero-Shot Generation against Learned Generators}
\label{exp:zeroshot}
\paragraph{Prompt-conditioned adapters.}
Drag-and-Drop LLMs (DnD)~\citep{liang2025dnd} map task prompts to LoRA weights with one generator per domain and backbone. We train one \ours generator on 1,970 adapters from 19 commonsense, math, and coding tasks on Qwen2.5-0.5B and 1.5B, conditioned on prompt embeddings and on the target architecture, and evaluate on tasks excluded from its training (Appendix~\ref{app:rebuttal-dnd}). \ours exceeds the three DnD generators on ARC-Challenge by more than 9 points with lower variance across adapters, is within 1.1 points on GSM8K, and on HumanEval trails in pass@1 while leading in pass@10 (Figure~\ref{fig:learned-gen}b).

\paragraph{Fixed architecture and Task.}
RPG~\citep{wang2025rpg} generates weights for a fixed architecture and task. In its LLaMA-7B rank-4 DoRA setting (50 checkpoints of one fine-tuning trajectory), \ours \textsc{Flow} reaches 76.64\% mean accuracy over seven benchmarks, against 76.56\% for RPG with BatchNorm recalibration and 76.63\% for the original adapter, with 33$\times$ fewer generator parameters and about 3.3~h of training versus 22.5~h under different schedules. A source-mean control reaches 76.65\%, so this setting does not test cross-architecture transfer (Appendix~\ref{app:rebuttal-rpg}).

\subsection{Cross-Architecture LoRA Transfer}
\label{exp:lora}

We next generate LoRA adapters, comparing \textsc{Mapper} and \textsc{Flow} (Section~\ref{sec:generative_strategies}) on a zoo of 330 adapters over 22 models from six families and 15 datasets, with the Llama family held out entirely (Appendix~\ref{app:lora}). The generators are task-conditioned (Section~\ref{sec:data-preproc}): one generator covers all tasks.

\paragraph{In-distribution reconstruction.}
On HellaSwag, adapters generated by \textsc{Flow} stay within 0.56 points of the original on all 22 training models, whereas \textsc{Mapper} drops by up to 4.37 points (Table~\ref{tab:lora_indist}).

\begin{figure}[t]
\centering
\begin{tikzpicture}
\begin{groupplot}[
  group style={group size=3 by 1, horizontal sep=0.9cm},
  scale only axis, width=0.265\textwidth, height=0.2\textwidth,
  xmin=-15, xmax=640, xtick={0,200,400,600},
  xlabel={Fine-tuning step},
  axis line style={gray!70}, tick style={gray!70}, major tick length=2pt,
  ymajorgrids, grid style={gray!18, line width=0.4pt},
  tick label style={font=\scriptsize}, label style={font=\footnotesize},
  xlabel style={yshift=2pt}, ylabel style={yshift=-3pt},
  title style={font=\footnotesize\bfseries, yshift=-4pt},
  legend style={font=\footnotesize, draw=none, fill=none, legend columns=3,
    /tikz/every even column/.append style={column sep=14pt}},
  legend image post style={line width=1.1pt},
]
\nextgroupplot[title={Llama-3.2-1B-Instruct}, ylabel={Accuracy (\%)},
  ymin=20, ymax=75, legend to name=loraleg]
\methods{\dataOneB}
\addlegendimage{randc, densely dashed, line width=1pt, mark=triangle, mark options={solid}}
\addlegendentry{Random init}
\addlegendimage{flowc, line width=1.3pt, mark=*}
\addlegendentry{Flow (generated)}
\addlegendimage{mapc, line width=0.8pt, mark=square*, mark options={fill=white}}
\addlegendentry{Mapper (generated)}

\nextgroupplot[title={Llama-3.2-3B-Instruct}, ymin=10, ymax=94]
\methods{\dataThreeB}

\nextgroupplot[title={Llama-3.1-8B-Instruct}, ymin=10, ymax=98]
\methods{\dataEightB}
\end{groupplot}

\begin{axis}[inset, at={($(group c2r1.south east)+(-4pt,11pt)$)},
  xmin=160, xmax=635, ymin=78, ymax=90.5, ytick={80,85,90}]
\methodsinset{\dataThreeB}{150}
\end{axis}
\begin{axis}[inset, at={($(group c3r1.south east)+(-4pt,11pt)$)},
  xmin=48, xmax=635, ymin=80, ymax=95, ytick={85,90,95}]
\methodsinset{\dataEightB}{50}
\end{axis}
\end{tikzpicture}\\[-1pt]
\pgfplotslegendfromname{loraleg}
\vspace{-4pt}
\caption{\textbf{Cross-architecture LoRA generation on held-out Llama models.} HellaSwag accuracy during LoRA fine-tuning
starting from random initialization and from adapters generated by Flow and Mapper.
Lines show the mean over seeds 11, 123, and 777; shaded regions show $\pm$1 standard deviation.
Insets zoom into later steps for 3B and 8B.}
\label{fig:lora-cross-arch}
\end{figure}
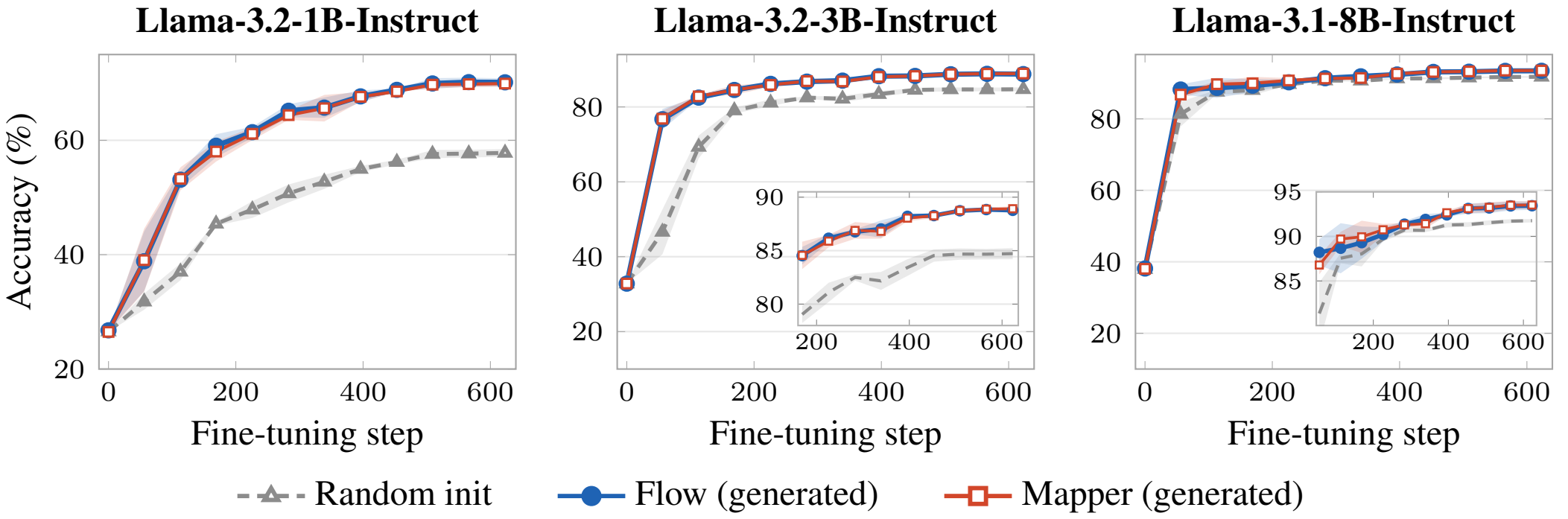

\paragraph{Transfer to a held-out family.}
We initialize LoRA fine-tuning of three held-out Llama models with a generated HellaSwag adapter, testing an unseen family on a seen task. Starting within 0.22 points of random initialization, both generated adapters have a higher mean at every later checkpoint, and \textsc{Flow} and \textsc{Mapper} end 12.35 and 12.13 points higher on 1B, 4.05 and 4.20 on 3B, and 1.68 and 1.76 on 8B (Figure~\ref{fig:lora-cross-arch}).

\input{data/data}
\input{data/macros}

\paragraph{Task conditioning and weight-statistics controls.}
For 329 of 330 generated adapters, the closest original adapter belongs to the correct task (mean cosine 0.83 vs.\ 0.46--0.47 to the closest wrong task). Conditioning the same generator on ARC or PIQA lowers HellaSwag accuracy from 50.09\% to 40.62\% and 39.84\%, and shuffling the generated weights gives 21.88\% (base 24.22\%). Against a statistics-matched Gaussian, a within-tensor shuffle, and a norm- and spectrum-preserving shuffle of the ground-truth adapters, \textsc{Flow} wins by 2.5--45.8 points in all four model--task settings; the controls stay at base accuracy although they match source moments and spectra more closely than \textsc{Flow} (Appendix~\ref{app:rebuttal-lora}). In these adapter settings, the gain therefore comes from coordinate-aligned structure, not from marginal or spectral matching.

\subsection{Size Transfer beyond the Source Zoo}
\label{exp:sizetransfer}
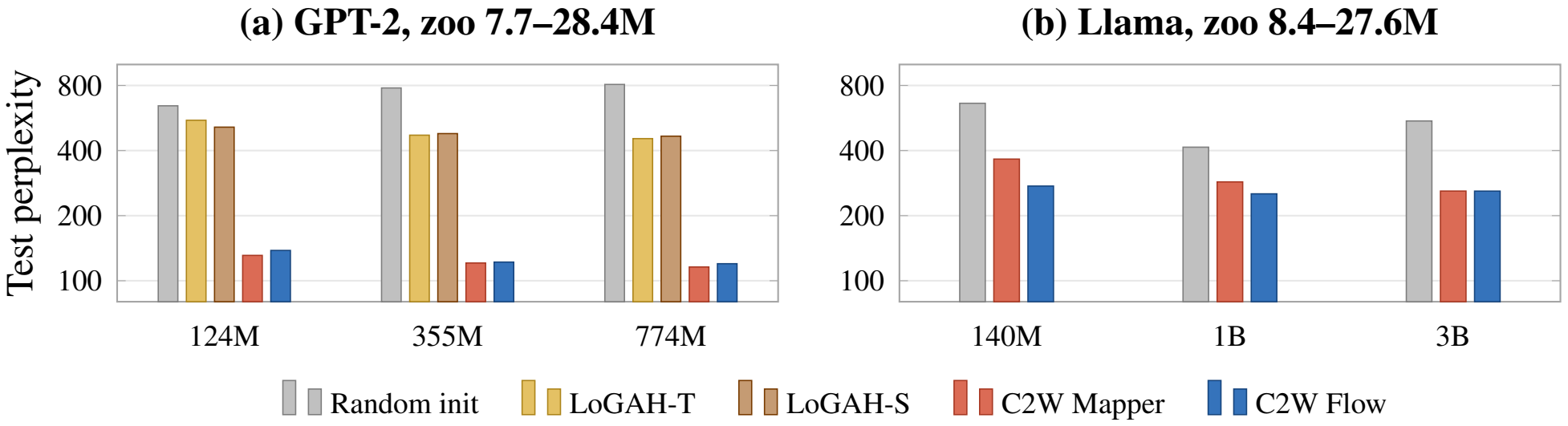
\begin{figure}[t]
\centering
\begin{tikzpicture}
\begin{groupplot}[
  group style={group size=2 by 1, horizontal sep=1.0cm},
  rebbar, width=0.39\textwidth, height=0.14\textwidth,
  legend style={font=\scriptsize, draw=none, fill=none, legend columns=5,
    /tikz/every even column/.append style={column sep=8pt}},
]
\nextgroupplot[title={(a) GPT-2, zoo 7.7--28.4M}, ylabel={Test perplexity},
  xticklabels from table={\gptsizetransfer}{size}, legend to name=sizeleg]
\addplot[barrandom] table[x=idx, y=random] {\gptsizetransfer}; \addlegendentry{Random init}
\addplot[barlogaht] table[x=idx, y=logaht] {\gptsizetransfer}; \addlegendentry{LoGAH-T}
\addplot[barlogahs] table[x=idx, y=logahs] {\gptsizetransfer}; \addlegendentry{LoGAH-S}
\addplot[barmapper] table[x=idx, y=mapper] {\gptsizetransfer}; \addlegendentry{\ours Mapper}
\addplot[barflow]   table[x=idx, y=flow]   {\gptsizetransfer}; \addlegendentry{\ours Flow}
\nextgroupplot[title={(b) Llama, zoo 8.4--27.6M},
  xticklabels from table={\llamasizetransfer}{size}, bar width=6pt]
\addplot[barrandom] table[x=idx, y=random] {\llamasizetransfer};
\addplot[barmapper] table[x=idx, y=mapper] {\llamasizetransfer};
\addplot[barflow]   table[x=idx, y=flow]   {\llamasizetransfer};
\end{groupplot}
\node[anchor=north] at ($(group c1r1.south east)!0.5!(group c2r1.south west)+(0,-0.45cm)$) {\pgfplotslegendfromname{sizeleg}};
\end{tikzpicture}
\caption{Size transfer to targets larger than every source model: WikiText-2 test perplexity (log scale, lower is better) at the validation-selected checkpoint. (a) GPT-2, mean of two seeds; LoGAH run in our settings. (b) Llama, single seed. Values in Tables~\ref{tab:app-logah} and~\ref{tab:app-llama}.}
\label{fig:size-transfer}
\end{figure}

LoGAH~\citep{zhou2024logah} predicts weights for larger transformers with graph hypernetworks. From 81 GPT-2-style models from the LoGAH zoo space (7.7--28.4M parameters, trained on WikiText-103), \ours initializes GPT-2 Small, Medium, and Large, the smallest 4.4$\times$ larger than any zoo model. After the same 100-epoch WikiText-2 schedule, \ours reaches 115.8--131.0 test perplexity versus 454.3--552.2 for LoGAH and 644.2--808.7 for random initialization (Figure~\ref{fig:size-transfer}a). \ours uses additional zoo supervision and LoGAH is run in our settings, so the comparison is not data- or compute-matched. From 59 Llama-style models with 8.4--27.6M parameters, \ours lowers perplexity over random initialization at 140M, 1B, and 3B, up to 116.5$\times$ larger than the largest source (Figure~\ref{fig:size-transfer}b; \textsc{Flow} uses a different learning rate at the two smaller sizes, and runs are single-seed).

\input{data/rebuttal_data}
\input{data/rebuttal_macros}

\subsection{Full-Model Initialization from Public Checkpoints}
\label{exp:full}



\begin{wraptable}{r}{0.52\textwidth}
\vspace{-12pt}
\centering
\caption{Zero-shot functional recovery of synthesized MobileLLM-R1-140M checkpoints, evaluated
directly on downstream benchmarks without fine-tuning. \textsc{Base} is the original pre-trained
checkpoint. MBPP and HumanEval report pass@1.}
\label{tab:strategy}
\scriptsize
\setlength{\tabcolsep}{2.2pt}
\newcommand{\pmstd}[1]{{\tiny$\pm$#1}}
\begin{tabular}{@{}l ccccc@{}}
\toprule
Strategy & MMLU & MBPP & HumanEval & IFEval & GSM8K \\
\midrule
\textsc{Base} & 24.41\pmstd{0.00} & \textbf{4.80}\pmstd{0.01} & \textbf{17.68}\pmstd{0.03} & 12.01\pmstd{0.01} & 19.26\pmstd{0.01} \\
\midrule
Direct & 24.03 & 4.02 & 17.02 & 11.15 & 18.58 \\
CVAE   & \textbf{24.85}\pmstd{0.10} & 4.60 & 16.46\pmstd{0.03} & 13.49\pmstd{0.01} & 19.33\pmstd{0.01} \\
CFM    & 24.43\pmstd{0.10} & 4.30 & 17.56\pmstd{0.02} & \textbf{13.50}\pmstd{0.01} & \textbf{19.43}\pmstd{0.01} \\
\bottomrule
\end{tabular}
\vspace{-8pt}
\end{wraptable}
We now generate full model weights from zoos of publicly released checkpoints and compare against random initialization and, where applicable, model morphisms ($G_{\mathrm{stack}}$ and HyperCloning)~\citep{baselinealmost, scaling-smart}. Source models and targets are listed in Appendix~\ref{app:model_zoo}, and training details in Appendix~\ref{app:training}.

\paragraph{Mapping a configuration to its pretrained weights.}
\label{exp:predictability}
We first test whether configuration recovers pre-trained weights on a single architecture, \texttt{MobileLLM-R1-140M}~\citep{mobilellm_r1_2025}, training each generator to predict its weight chunks from configuration and chunk index. Table~\ref{tab:strategy} evaluates the synthesized checkpoints directly, without fine-tuning; CVAE and \textsc{Flow} entries are the mean and standard deviation over three generator samples. \textsc{Mapper} scores below both generative variants on MMLU, MBPP, IFEval, and GSM8K, while \textsc{Flow} matches or exceeds the pre-trained checkpoint on MMLU, IFEval, and GSM8K and is within 0.12 points on HumanEval. \textsc{Mapper} is cheaper at inference but recovers less function in this setting. Latent alignment improves this functional recovery (Appendix~\ref{exp:ablation_alignment}).

\pgfplotstableread{
step random ours baseline
1 10.9968 5.5043 5.4086
50 10.0072 5.3810 5.2797
100 8.8343 3.7951 3.7132
150 7.9555 2.5521 2.5502
200 7.2041 2.3581 2.3683
250 6.5823 2.3082 2.3142
300 6.1256 2.2670 2.2706
350 5.8199 2.2602 2.2627
400 5.5699 2.2440 2.2443
450 5.3418 2.2223 2.2215
500 5.1831 2.2100 2.2120
550 5.0152 2.1916 2.1951
600 4.8579 2.1736 2.1741
650 4.7269 2.1589 2.1551
700 4.6266 2.1583 2.1606
750 4.5126 2.1432 2.1482
800 4.3937 2.1322 2.1288
850 4.2855 2.1326 2.1224
900 4.1744 2.1128 2.1026
950 4.0647 2.0955 2.0943
1000 3.9835 2.0987 2.0951
1050 3.8597 2.0738 2.0699
1100 3.7644 2.0727 2.0588
1150 3.6639 2.0619 2.0657
1200 3.5766 2.0533 2.0483
1250 3.4838 2.0449 2.0340
1300 3.4070 2.0379 2.0236
1350 3.3302 2.0435 2.0230
1400 3.2698 2.0285 2.0067
1450 3.2134 2.0279 2.0050
1500 3.1657 2.0279 2.0111
1550 3.1269 2.0238 2.0056
1600 3.0571 1.9946 1.9852
1650 3.0362 1.9924 1.9870
1700 2.9766 1.9703 1.9657
1750 2.9600 1.9845 1.9828
1800 2.9330 1.9866 1.9818
1850 2.8839 1.9704 1.9627
1900 2.8637 1.9620 1.9580
1950 2.8432 1.9634 1.9615
2000 2.8006 1.9476 1.9408
2050 2.7857 1.9542 1.9442
2100 2.7682 1.9541 1.9451
2150 2.7444 1.9481 1.9457
2200 2.7209 1.9382 1.9356
2250 2.7050 1.9346 1.9307
2300 2.6889 1.9325 1.9313
2350 2.6624 1.9198 1.9212
2400 2.6506 1.9204 1.9273
2450 2.6321 1.9133 1.9241
2500 2.6366 1.9275 1.9292
2550 2.6136 1.9204 1.9193
2600 2.5763 1.8985 1.8966
2650 2.5608 1.8941 1.8919
2700 2.5542 1.8951 1.8898
2750 2.5472 1.8925 1.8874
2800 2.5418 1.9045 1.9006
2850 2.5229 1.8914 1.8933
2900 2.5068 1.8831 1.8804
2950 2.5076 1.8874 1.8855
3000 2.4823 1.8733 1.8758
3050 2.4712 1.8726 1.8792
3100 2.4639 1.8712 1.8787
3150 2.4615 1.8698 1.8735
3200 2.4522 1.8683 1.8682
3250 2.4504 1.8714 1.8711
3300 2.4277 1.8581 1.8624
3350 2.4315 1.8719 1.8936
3400 2.4264 1.8714 1.8962
3450 2.4115 1.8648 1.8751
3500 2.4027 1.8581 1.8694
3550 2.3891 1.8501 1.8577
3600 2.3883 1.8524 1.8585
3650 2.3803 1.8552 1.8659
3700 2.3653 1.8425 1.8537
3750 2.3575 1.8397 1.8508
3800 2.3670 1.8512 1.8644
3850 2.3575 1.8495 1.8602
3900 2.3474 1.8452 1.8520
3950 2.3323 1.8348 1.8412
4000 2.3378 1.8411 1.8456
4050 2.3293 1.8397 1.8431
4100 2.3191 1.8340 1.8369
4150 2.3146 1.8314 1.8334
4200 2.3089 1.8300 1.8320
4250 2.3023 1.8291 1.8311
4300 2.2851 1.8206 1.8229
4350 2.2956 1.8338 1.8370
4400 2.2853 1.8252 1.8265
4450 2.2859 1.8243 1.8258
4500 2.2769 1.8232 1.8248
4550 2.2661 1.8182 1.8188
4600 2.2548 1.8129 1.8143
4650 2.2561 1.8126 1.8136
4700 2.2411 1.8039 1.8065
4750 2.2566 1.8213 1.8233
4800 2.2311 1.8041 1.8058
4850 2.2394 1.8102 1.8124
4900 2.2381 1.8170 1.8186
4950 2.2354 1.8180 1.8180
5000 2.2307 1.8152 1.8145
5050 2.2254 1.8127 1.8138
5100 2.2239 1.8147 1.8159
5150 2.2271 1.8232 1.8244
5200 2.1911 1.7907 1.7917
5250 2.2039 1.8030 1.8044
5300 2.1963 1.8013 1.8029
5350 2.2022 1.8089 1.8103
5400 2.1834 1.7996 1.8011
5450 2.1866 1.7990 1.8006
5500 2.1755 1.7915 1.7930
5550 2.1766 1.7997 1.8002
5600 2.1867 1.8099 1.8110
5650 2.1828 1.8101 1.8115
5700 2.1665 1.7960 1.7975
5750 2.1679 1.7967 1.7984
5800 2.1665 1.8007 1.8021
5850 2.1714 1.8051 1.8066
5900 2.1551 1.7976 1.7988
5950 2.1637 1.8069 1.8085
6000 2.1562 1.7989 1.8005
6050 2.1460 1.7931 1.7948
6100 2.1410 1.7902 1.7917
6150 2.1598 1.8094 1.8110
6200 2.1492 1.8023 1.8040
6250 2.1621 1.8151 1.8169
6300 2.1476 1.8044 1.8058
6350 2.1319 1.7939 1.7957
6400 2.1415 1.8002 1.8018
6450 2.1218 1.7873 1.7888
6500 2.1440 1.8066 1.8081
6550 2.1373 1.8016 1.8032
6600 2.1174 1.7888 1.7905
6650 2.1293 1.7993 1.8012
6700 2.1428 1.8101 1.8118
6750 2.1243 1.7947 1.7965
6800 2.1434 1.8136 1.8153
6850 2.1282 1.7999 1.8018
6900 2.1222 1.7968 1.7986
6950 2.1203 1.7931 1.7948
7000 2.1144 1.7908 1.7926
7050 2.1059 1.7846 1.7863
7100 2.1223 1.7976 1.7991
7150 2.1305 1.8037 1.8054
7200 2.1348 1.8094 1.8111
7250 2.1365 1.8088 1.8105
7300 2.1181 1.7956 1.7971
7350 2.1177 1.7971 1.7988
7400 2.1147 1.7934 1.7954
7450 2.1066 1.7860 1.7878
}\dataGstack
\pgfplotstableread{
step random ours baseline
1 11.1751 4.5783 2.2698
50 9.6721 3.9701 2.3171
100 7.8264 2.5311 2.2688
150 6.7726 2.3528 2.2435
200 6.1697 2.2814 2.2194
250 5.7338 2.2244 2.1823
300 5.4215 2.1776 2.1450
350 5.2131 2.1642 2.1375
400 5.0226 2.1411 2.1183
450 4.8216 2.1122 2.0948
500 4.6764 2.1018 2.0858
550 4.5218 2.0840 2.0674
600 4.3787 2.0662 2.0492
650 4.2529 2.0519 2.0357
700 4.1595 2.0564 2.0415
750 4.0493 2.0418 2.0311
800 3.9327 2.0263 2.0160
850 3.8299 2.0245 2.0179
900 3.7267 2.0146 2.0084
950 3.6237 2.0059 2.0005
1000 3.5494 2.0118 2.0063
1050 3.4324 1.9902 1.9892
1100 3.3492 1.9886 1.9843
1150 3.2708 1.9898 1.9812
1200 3.2003 1.9838 1.9784
1250 3.1360 1.9762 1.9723
1300 3.0802 1.9690 1.9694
1350 3.0264 1.9812 1.9713
1400 2.9832 1.9662 1.9644
1450 2.9477 1.9652 1.9762
1500 2.9347 1.9696 1.9749
1550 2.8898 1.9679 1.9704
1600 2.8325 1.9515 1.9514
1650 2.8190 1.9566 1.9550
1700 2.7722 1.9360 1.9364
1750 2.7679 1.9524 1.9517
1800 2.7478 1.9653 1.9598
1850 2.7065 1.9507 1.9351
1900 2.6889 1.9418 1.9336
1950 2.6774 1.9448 1.9403
2000 2.6386 1.9288 1.9257
2050 2.6313 1.9326 1.9297
2100 2.6114 1.9283 1.9300
2150 2.6041 1.9399 1.9295
2200 2.5849 1.9263 1.9274
2250 2.5707 1.9188 1.9177
2300 2.5852 1.9181 1.9155
2350 2.5768 1.9178 1.9189
2400 2.5320 1.9134 1.9082
2450 2.5131 1.9000 1.8954
2500 2.5168 1.9099 1.9074
2550 2.4970 1.9021 1.8992
2600 2.4630 1.8800 1.8768
2650 2.4501 1.8740 1.8720
2700 2.4463 1.8720 1.8700
2750 2.4403 1.8740 1.8704
2800 2.4377 1.8799 1.8801
2850 2.4242 1.8747 1.8787
2900 2.4065 1.8591 1.8650
2950 2.4054 1.8641 1.8651
3000 2.3839 1.8498 1.8546
3050 2.3892 1.8508 1.8516
3100 2.3904 1.8491 1.8501
3150 2.3675 1.8441 1.8448
3200 2.3587 1.8408 1.8419
3250 2.3565 1.8427 1.8429
3300 2.3365 1.8302 1.8304
3350 2.3429 1.8409 1.8416
3400 2.3367 1.8390 1.8421
3450 2.3220 1.8277 1.8366
3500 2.3129 1.8251 1.8310
3550 2.2999 1.8155 1.8194
3600 2.2993 1.8161 1.8186
3650 2.2938 1.8216 1.8213
3700 2.2817 1.8086 1.8071
3750 2.2716 1.8006 1.8008
3800 2.2799 1.8123 1.8116
3850 2.2754 1.8111 1.8112
3900 2.2662 1.8057 1.8124
3950 2.2492 1.7941 1.7965
4000 2.2546 1.8006 1.8061
4050 2.2461 1.7963 1.7989
4100 2.2563 1.7910 1.7980
4150 2.2376 1.7863 1.7905
4200 2.2275 1.7864 1.7890
4250 2.2216 1.7829 1.7849
4300 2.2084 1.7740 1.7786
4350 2.2165 1.7871 1.7912
4400 2.2068 1.7776 1.7800
4450 2.2034 1.7760 1.7773
4500 2.1957 1.7724 1.7739
4550 2.1852 1.7670 1.7706
4600 2.1738 1.7600 1.7625
4650 2.1764 1.7604 1.7622
4700 2.1617 1.7512 1.7535
4750 2.1770 1.7678 1.7695
4800 2.1510 1.7486 1.7495
4850 2.1589 1.7549 1.7574
4900 2.1570 1.7600 1.7609
4950 2.1560 1.7591 1.7605
5000 2.1515 1.7559 1.7568
5050 2.1437 1.7523 1.7534
5100 2.1436 1.7541 1.7552
5150 2.1465 1.7619 1.7631
5200 2.1109 1.7289 1.7301
5250 2.1253 1.7413 1.7439
5300 2.1165 1.7373 1.7383
5350 2.1202 1.7441 1.7460
5400 2.1026 1.7342 1.7355
5450 2.1050 1.7338 1.7349
5500 2.0932 1.7256 1.7269
5550 2.0957 1.7324 1.7334
5600 2.1068 1.7444 1.7454
5650 2.1019 1.7433 1.7443
5700 2.0857 1.7290 1.7299
5750 2.0855 1.7289 1.7299
5800 2.0850 1.7334 1.7346
5850 2.0896 1.7367 1.7378
5900 2.0729 1.7276 1.7286
5950 2.0824 1.7391 1.7397
6000 2.0747 1.7307 1.7316
6050 2.0647 1.7250 1.7258
6100 2.0601 1.7217 1.7225
6150 2.0773 1.7397 1.7408
6200 2.0674 1.7334 1.7344
6250 2.0802 1.7467 1.7476
6300 2.0653 1.7343 1.7352
6350 2.0486 1.7227 1.7234
6400 2.0577 1.7297 1.7305
6450 2.0376 1.7153 1.7164
6500 2.0601 1.7358 1.7368
6550 2.0538 1.7313 1.7324
6600 2.0345 1.7170 1.7177
6650 2.0458 1.7286 1.7292
6700 2.0594 1.7396 1.7404
6750 2.0399 1.7226 1.7234
6800 2.0597 1.7427 1.7435
6850 2.0452 1.7311 1.7318
6900 2.0374 1.7255 1.7262
6950 2.0362 1.7224 1.7232
7000 2.0302 1.7205 1.7213
7050 2.0220 1.7132 1.7136
7100 2.0383 1.7274 1.7283
7150 2.0445 1.7320 1.7327
7200 2.0516 1.7397 1.7407
7250 2.0529 1.7401 1.7409
7300 2.0338 1.7245 1.7253
7350 2.0339 1.7268 1.7277
7400 2.0297 1.7210 1.7219
7450 2.0236 1.7159 1.7166
}\dataHyperCloning
\newcommand{\growthpanel}[8]{%
\begin{tikzpicture}
\begin{axis}[name=main,
  scale only axis, width=0.78\linewidth, height=0.46\linewidth,
  xmin=0, xmax=7550, ymin=1.2, ymax=11.6,
  xtick={0,2000,4000,6000}, scaled x ticks=false,
  xticklabel={\pgfmathprintnumber[fixed,1000 sep={}]{\tick}},
  ytick={2,4,6,8,10},
  xlabel={Step}, ylabel={Training loss},
  axis line style={gray!70}, tick style={gray!70}, major tick length=2pt,
  ymajorgrids, grid style={gray!18, line width=0.4pt},
  tick label style={font=\scriptsize}, label style={font=\footnotesize},
  xlabel style={yshift=2pt}, ylabel style={yshift=-3pt},
  legend style={font=\scriptsize, draw=none, fill=none, legend columns=3,
    /tikz/every even column/.append style={column sep=5pt},
    at={(0.5,-0.25)}, anchor=north},
  legend cell align=left, legend image post style={line width=1.1pt, xscale=0.7}]
\addplot[randc, line width=1.1pt] table[x=step, y=random]{#1};
\addlegendentry{Random init}
\addplot[flowc, line width=1.1pt] table[x=step, y=ours]{#1};
\addlegendentry{Ours (C2W)}
\addplot[basec, line width=1.1pt, densely dashed] table[x=step, y=baseline]{#1};
\addlegendentry{#2}
\draw[gray!80, line width=0.5pt] (axis cs:7200,1.6) rectangle (axis cs:7400,2.25);
\coordinate (zl) at (axis cs:7200,2.25);
\coordinate (zr) at (axis cs:7400,2.25);
\end{axis}
\begin{axis}[name=ins, at={($(main.north east)+(-24pt,-6pt)$)}, anchor=north east,
  scale only axis, width=0.38\linewidth, height=0.19\linewidth,
  xmin=7190, xmax=7410, ymin=#3, ymax=#4, xtick={7200,7400}, ytick={#5},
  scaled x ticks=false, xticklabel={\pgfmathprintnumber[fixed,1000 sep={}]{\tick}},
  yticklabel style={/pgf/number format/.cd, fixed, precision=2, fixed zerofill},
  tick label style={font=\tiny}, major tick length=1.5pt,
  axis background/.style={fill=white}, axis line style={gray!70},
  ymajorgrids, grid style={gray!18}, clip=false,
  every axis plot/.append style={mark size=0.8pt}]
\addplot[flowc, line width=1pt, mark=*] table[x=step, y=ours, restrict x to domain=7200:7400]{#1};
\addplot[basec, line width=1pt, densely dashed, mark=square*, mark options={solid}] table[x=step, y=baseline, restrict x to domain=7200:7400]{#1};
\node[font=\tiny\bfseries, text=basec, anchor=west, inner sep=1pt, yshift=3.5pt] at (axis cs:7410,#8) {#7};
\node[font=\tiny\bfseries, text=flowc, anchor=west, inner sep=1pt, yshift=-3.5pt] at (axis cs:7410,#8) {#6};
\end{axis}
\draw[gray!80, line width=0.4pt, densely dotted] (zl) -- (ins.south west);
\draw[gray!80, line width=0.4pt, densely dotted] (zr) -- (ins.south east);
\end{tikzpicture}}
\begin{figure}[t]
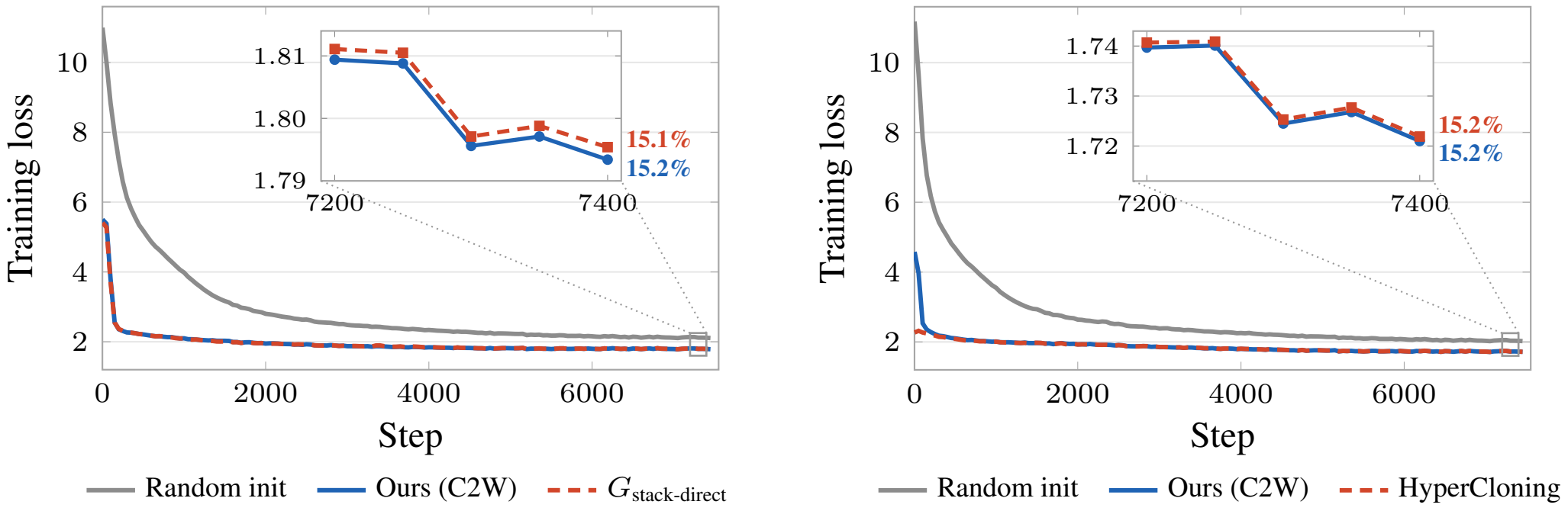

\centering
\begin{subfigure}[t]{0.49\textwidth}
\centering
\growthpanel{\dataGstack}{$G_{\text{stack-direct}}$}{1.790}{1.814}{1.79,1.80,1.81}{15.2\%}{15.1\%}{1.7944}
\caption{Ours vs.\ $G_{\text{stack-direct}}$}
\end{subfigure}\hfill
\begin{subfigure}[t]{0.49\textwidth}
\centering
\growthpanel{\dataHyperCloning}{HyperCloning}{1.713}{1.743}{1.72,1.73,1.74}{15.2\%}{15.2\%}{1.7215}
\caption{Ours vs.\ HyperCloning}
\end{subfigure}
\caption{Training loss for expanded target models under different initialization strategies.
\textbf{(a)} OPT-1.3B expanded from OPT-350M via Gstack-direct. \textbf{(b)} Pythia-1.4B expanded
from Pythia-410M via HyperCloning. All runs compare C2W, the respective morphism baseline, and
random initialization under identical optimization settings. Insets zoom into steps 7200 to 7400;
percentages give the reduction in training loss relative to random initialization at step 7400.}
\label{fig:growth-baselines}
\end{figure}

\paragraph{Comparison with model morphisms.}
\label{exp:baselines}
HyperCloning widens Pythia-410M to Pythia-1.4B, and $G_{\mathrm{stack}}$ stacks layers of OPT-350M to initialize OPT-1.3B. A single generator initializes both targets, and all runs are pre-trained for approximately 1B tokens under matched settings (Figure~\ref{fig:growth-baselines}). Against $G_{\mathrm{stack}}$, \ours reduces loss rapidly during warm-up and maintains slightly lower loss through later training; against HyperCloning, it closes an initial gap and tracks the baseline closely. In both settings, \ours improves over random initialization. Because both targets are expansions of models in the source zoo, the generated weights may lie close to those of structurally neighboring sources. The difference from morphisms is that one generator serves both expansion directions without handcrafted source-to-target transformations.

\begin{wraptable}{r}{0.40\textwidth}
\vspace{-12pt}
\centering
\caption{Downstream benchmark performance of the held-out MobileLLM-R1-140M (seed 42). The best result in each row is shown in bold.}
\label{tab:downstream_results}
\scriptsize
\setlength{\tabcolsep}{3pt}
\begin{tabular}{@{}llll@{}}
\toprule
Benchmark & Ours & Scratch & Gain \\
\midrule
ARC Challenge        & \textbf{21.84\%} & 21.67\% & +0.17 \\
ARC Easy             & \textbf{36.49\%} & 31.44\% & +5.05 \\
MMLU (5-shot, Peak)  & \textbf{27.37\%} & 25.45\% & +1.92 \\
\bottomrule
\end{tabular}
\vspace{-8pt}
\end{wraptable}
\paragraph{Held-out MobileLLM architecture.}
\label{subsec:generalization_unseen}
We initialize MobileLLM-R1-140M, which is excluded from generator training while MobileLLM-R1-360M is in the zoo, and pre-train for 1B tokens on SlimPajama-6B. The two initializations have similar test loss and perplexity (Figure~\ref{fig:training_metrics}) but differ on downstream accuracy (Figure~\ref{fig:eval_curves}). The largest gain is on ARC-Easy, from 31.44\% to 36.49\% (+5.05; Table~\ref{tab:downstream_results}). Over three additional seeds (Table~\ref{tab:mobilellm_seeds}), \ours keeps a higher mean ARC-Easy accuracy (35.41\% vs.\ 33.61\%), whereas ARC-Challenge accuracy is identical in mean (16.81\%) and MMLU remains close to chance for both initializations (25.64\% vs.\ 25.28\%).
We then exclude every MobileLLM checkpoint and train the generator on SmolLM2-135M, SmolLM2-360M, and Qwen3-0.6B-Base, which differ from the target in query/key normalization, rotary layout, and tokenizer. Over three target-training seeds, \textsc{Flow} improves over random initialization in final test cross-entropy (3.680 vs.\ 3.717) and 8-task average accuracy (42.28\% vs.\ 40.48\%), whereas unmodified \textsc{Mapper} does not (3.889, 39.28\%), and copying the closest source checkpoint remains stronger (3.490, 45.21\%; Table~\ref{tab:app-mobilellm}); ablations indicate that much of the gain of \ours comes from the generated embeddings (Appendix~\ref{app:rebuttal-mobilellm})


\begin{figure}[t]
\centering
\scalebox{0.85}{%
\begin{minipage}{\textwidth}
\centering
\begin{subfigure}[t]{0.55\textwidth}
    \centering
    \includegraphics[width=\linewidth]{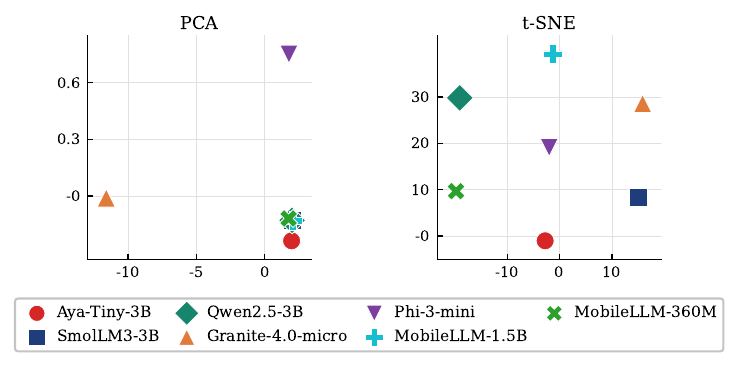}
    \caption{Architecture embeddings via PCA and t-SNE.}
    \label{fig:config_embedding}
\end{subfigure}
\hfill
\begin{subfigure}[t]{0.44\textwidth}
    \centering
    \includegraphics[width=\linewidth]{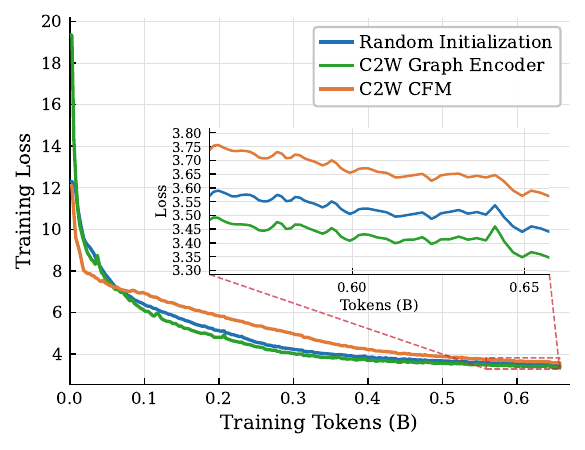}
    \caption{Training loss for Llama-3.2-3B on FineWeb-Edu.}
    \label{fig:llama3b_loss}
\end{subfigure}
\end{minipage}%
}
\vspace{-4pt}
\caption{Scaling \ours to 3B parameters. (a)~Graph-encoder embeddings of the seven source models. (b)~Graph-conditioned \ours converges faster than random initialization; \textsc{Flow} underperforms at this scale.}
\label{fig:scaling}
\vspace{-6pt}
\end{figure}

\paragraph{Scaling to 3B parameters.}
\label{sec:scaling}
We initialize \texttt{meta-llama/Llama-3.2-3B}, unseen during generator training, from seven open-weight LLMs of six families (Table~\ref{tab:scaler_models}). On FineWeb-Edu, graph-conditioned \ours converges faster than random initialization throughout and reaches the lowest loss at 0.66B tokens (3.35 vs.\ 3.44), whereas \textsc{Flow} with flat conditioning does not match random initialization within the same budget (Figure~\ref{fig:llama3b_loss}). As the two pipelines also differ in chunk size, decoder, and objective (Appendix~\ref{app:pipelines}), this is a feasibility result, not a controlled ablation.

\subsection{Long-Horizon Pre-training on a Controlled Zoo}
\label{sec:pretrain-init}

We extend pre-training to 10B tokens on GPT-small and 5B tokens on U4, two held-out targets: GPT-small shares the configuration of source model F1-XL, and U4 (12 layers, width 1536) is an unseen configuration larger than every source model. A generator trained on eight models that we pre-train ourselves initializes both, and we track the DCLM score against random initialization and, on U4, HyperCloning~\citep{scaling-smart} (Appendix~\ref{app:model_zoo}).
\input{data/data_dclm}
\input{data/macros_dclm}

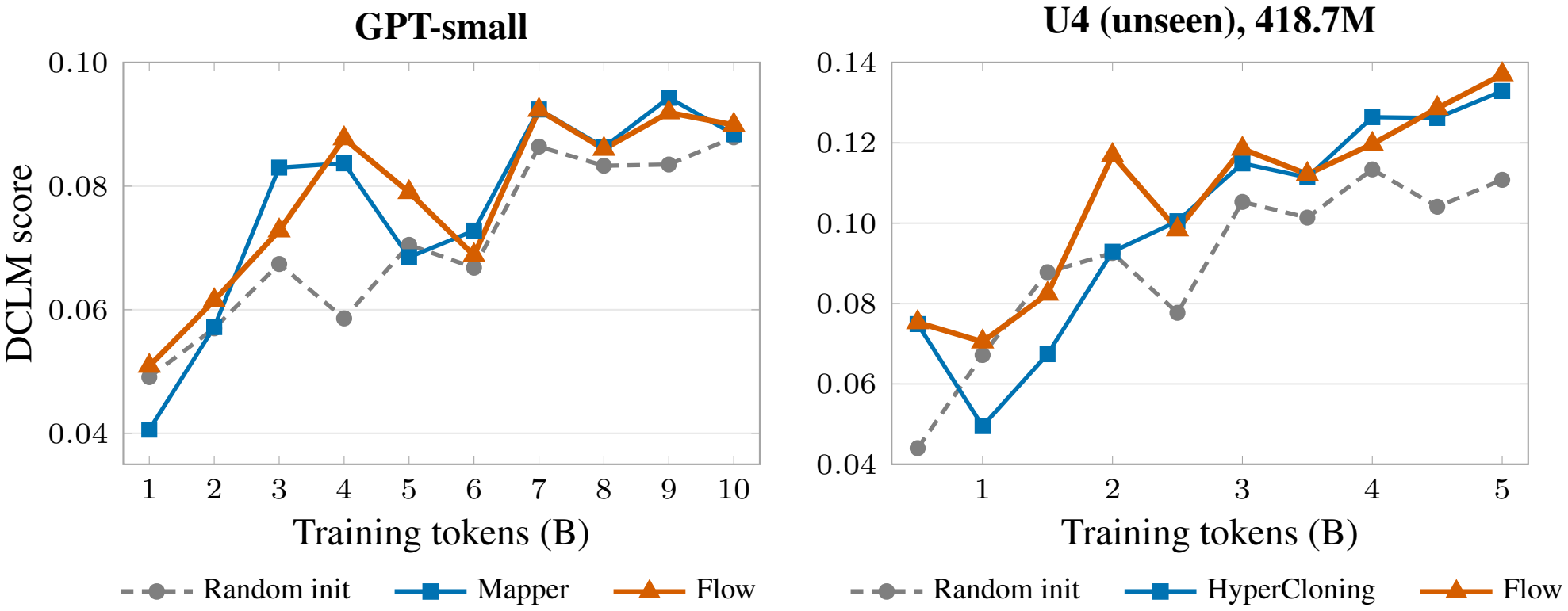
\begin{figure}[t]
\centering
\begin{tikzpicture}
\begin{groupplot}[
  group style={group size=2 by 1, horizontal sep=1.1cm},
  scale only axis, width=0.38\textwidth, height=0.24\textwidth,
  xlabel={Training tokens (B)},
  axis line style={gray!70}, tick style={gray!70}, major tick length=2pt,
  ymajorgrids, grid style={gray!18, line width=0.4pt},
  tick label style={font=\scriptsize}, label style={font=\footnotesize},
  xlabel style={yshift=2pt}, ylabel style={yshift=-3pt},
  title style={font=\footnotesize\bfseries, yshift=-4pt, align=center},
  yticklabel style={/pgf/number format/.cd, fixed, fixed zerofill, precision=2},
  scaled y ticks=false,
  legend style={font=\scriptsize, draw=none, fill=none, legend columns=3,
    at={(0.5,-0.24)}, anchor=north,
    /tikz/every even column/.append style={column sep=8pt}},
  legend image post style={line width=1.1pt},
]
\nextgroupplot[title={GPT-small}, ylabel={DCLM score},
  xmin=0.6, xmax=10.4, xtick={1,...,10},
  ymin=0.035, ymax=0.1, ytick={0.04,0.06,0.08,0.10}]
\addplot[dclmrand] table[x=tokens, y=random] {\dclmGPTsmall};
\addlegendentry{Random init}
\addplot[dclmcomp] table[x=tokens, y=mapper] {\dclmGPTsmall};
\addlegendentry{Mapper}
\addplot[dclmours] table[x=tokens, y=flow] {\dclmGPTsmall};
\addlegendentry{Flow}

\nextgroupplot[title={U4 (unseen), 418.7M},
  xmin=0.3, xmax=5.2, xtick={1,2,3,4,5},
  ymin=0.04, ymax=0.14, ytick={0.04,0.06,...,0.14}]
\addplot[dclmrand] table[x=tokens, y=random] {\dclmUfour};
\addlegendentry{Random init}
\addplot[dclmcomp] table[x=tokens, y=hyperclone] {\dclmUfour};
\addlegendentry{HyperCloning}
\addplot[dclmours] table[x=tokens, y=c2wcfm] {\dclmUfour};
\addlegendentry{Flow}
\end{groupplot}
\end{tikzpicture}
\vspace{-4pt}
\caption{\textbf{DCLM score during pre-training from generated
initializations.} Left: GPT-small, 10B tokens. Right: U4
(12L $\times$ 1536W $\times$ 24H, 418.7M), an unseen architecture larger than
every model in the pretrained set, 5B tokens, seed 111.}
\label{fig:dclm-pretrain}
\end{figure}
On GPT-small (Figure~\ref{fig:dclm-pretrain}, left), \textsc{Flow} scores above random initialization at all ten checkpoints and \textsc{Mapper} at eight. Both reach the final random-initialization score (0.0879 at 10B) by 7B tokens. At 10B, the three runs converge: 0.0899 (\textsc{Flow}), 0.0884 (\textsc{Mapper}), and 0.0879 (random).
On U4 (Figure~\ref{fig:dclm-pretrain}, right), \textsc{Flow} scores above random initialization at nine of ten checkpoints and above HyperCloning at eight. \textsc{Flow} surpasses the final random-initialization score (0.1108) at 2.0B tokens and ends at 0.1370, compared with 0.1329 for HyperCloning. Unlike on GPT-small, the gain over random initialization on U4 remains at the end of the budget. Training loss at 5B tokens shows the same ordering (\textsc{Flow} 2.9666, HyperCloning 2.9770, random 3.0298; Appendix~\ref{app:rebuttal-fig8}); given the small margin, we claim parity with HyperCloning on U4, without a handcrafted transformation.

We discuss limitations in Appendix~\ref{app:limitations}.

\section{Conclusion}
\label{sec:conclusion}

We presented \ours, an architecture-conditioned framework for generating LLM initializations directly in weight space. By modeling pre-trained parameters as structured data conditioned on architectural metadata, \ours moves beyond random initialization and handcrafted model-growth rules. Generated LoRA adapters transfer to a model family excluded from generator training and improve fine-tuning over random initialization. On full decoder-only LLMs, \ours improves pre-training dynamics, is competitive with specialized expansion baselines, and generalizes to held-out architectures, including an excluded model family, outperforms LoGAH in GPT-2 size transfer under our settings and DnD on held-out ARC-Challenge; full-model gains are modest and vary with the generation variant, pretraining data, and zoo. These findings suggest that architectural structure is a useful signal for generative initialization and compute-efficient LLM architecture exploration. 

\Needspace{5\baselineskip}
\section*{Reproducibility Statement}
Except for the zoos we pre-train for controlled studies (Sections~\ref{exp:sizetransfer} and~\ref{sec:pretrain-init}), all source models are publicly released checkpoints on the Hugging Face Hub, and all pre-training and fine-tuning data (SlimPajama-6B, FineWeb-Edu, and the LoRA datasets) are publicly available. Appendix~\ref{app:protocols} lists the setting of every experiment, including source models, targets, chunk size, number of training chunks, generator training, and number of runs. Appendices~\ref{app:lora} and~\ref{app:model_zoo} list the LoRA and full-model zoos, Appendix~\ref{app:graph_details} specifies the architecture graph, and Appendix~\ref{app:implementation} gives the generator architectures, objectives, and optimization hyperparameters. The code will be released upon acceptance.

\section*{Broader Impact}

By generating effective initializations directly from architectural metadata, this work can reduce the computational and environmental cost of training large language models, broadening access for resource-constrained researchers and institutions. While lowering the barrier to producing capable models may amplify existing misuse risks, these concerns are shared across efficiency-oriented research and are best addressed through complementary efforts in alignment and responsible deployment. Our method does not introduce new model capabilities; it offers a more efficient path to the same endpoint.

\ificlrfinal
\section*{Acknowledgments}
This work was supported by Institute for Information \& Communications Technology Planning \& Evaluation (IITP) grant funded by the Korea government (MSIT) (RS-2019-II190075, Artificial Intelligence Graduate School Program (KAIST)), National Research Foundation of Korea (NRF) grant funded by the Korea government (MSIT) (No.~RS-2023-00256259), Institute of Information \& Communications Technology Planning \& Evaluation (IITP) grant funded by the Korea government (MSIT) (No.~RS-2022-II220713, Meta-learning Applicable to Real-world Problems), the ``Advanced GPU Utilization Support Program'' funded by the Government of the Republic of Korea (Ministry of Science and ICT), the InnoCORE program of the Ministry of Science and ICT (No.~N10250156), and the 2026 Google TPU Research \& Education Awards.
\fi


\bibliography{iclr2027_conference}
\bibliographystyle{iclr2027_conference}

\appendix

\section{Limitations and Future Directions}
\label{app:limitations}
Due to computational constraints, our study is limited to target models up to 3B parameters and fixed-budget pre-training runs. Full-model gains are modest and depend on the generation variant, the pretraining data, and the zoo composition: with the same zoo, changing only the pretraining dataset changed the transfer gap substantially, and we have not characterized this dependence. When a zoo is trained for the purpose, its cost is an upfront investment amortized across targets: the controlled zoo of Section~\ref{sec:pretrain-init} contains eight models pre-trained for 10B tokens each. We report generator training and generation cost separately from target training (Appendix~\ref{app:protocols}), and our token-saving statements concern target training only. In future work, we will investigate these limitations, including the manifold properties of the pretrained-weight distribution for better initialization. The LoRA transfer experiment covers one held-out model family on a target task seen during generator training. While \ours improves convergence and downstream performance over random initialization, generated checkpoints do not yet match fully pre-trained models in zero-shot quality, and cross-architecture generation remains more challenging than cross-dataset generation. Future work should scale the model zoo, extend training horizons, and improve sampling quality for stronger generalization to unseen architectures.


\section{Experimental Protocols and Generator Cost}
\label{app:protocols}

Table~\ref{tab:protocols} summarizes the setting of each LoRA and full-model experiment; the settings of the additional comparisons are given in Appendix~\ref{app:rebuttal}, and the generator pipeline of every setting in Table~\ref{tab:pipelines}. Within each experiment, all generators are trained on the same chunk-level data. For \textsc{Mapper} and the CVAE, training stops once reconstructed weights match the target weights to approximately two decimal places, within the maximum number of epochs listed.

\begin{table}[h]
\centering
\caption{Generator pipeline per setting. In every setting, the autoencoder is trained first, then \textsc{Mapper} and \textsc{Flow} (Section~\ref{sec:generative_strategies}); both output weights, \textsc{Flow} by decoding its generated latents.}
\label{tab:pipelines}
\small
\setlength{\tabcolsep}{4pt}
\begin{tabular}{@{}>{\raggedright\arraybackslash}p{3.4cm}>{\raggedright\arraybackslash}p{3.0cm}>{\raggedright\arraybackslash}p{3.3cm}>{\raggedright\arraybackslash}p{3.6cm}@{}}
\toprule
Setting & Generated unit & Autoencoder & Conditioning \\
\midrule
NNiT policies (\ref{exp:poc}) & Layer-pooled chunks & Frozen pretrained AE & Architecture, task \\
DnD adapters (\ref{exp:zeroshot}) & Whole adapter (all patches jointly) & Frozen full-width CVAE & Prompt tokens, adapter metadata \\
RPG adapters (\ref{exp:zeroshot}) & Whole adapter & Full-width CVAE & Metadata (+ checkpoint ID or progress) \\
LoRA zoo (\ref{exp:lora}) & Chunks (Sec.~\ref{sec:data-preproc}) & CVAE & Architecture, task ID, task text \\
GPT-2 size transfer (\ref{exp:sizetransfer}) & Chunks & CVAE & Architecture \\
Llama size transfer (\ref{exp:sizetransfer}) & Chunks & Graph-conditioned CVAE, frozen decoder & Architecture graph \\
MobileLLM, morphisms (\ref{exp:full}) & Chunks & CVAE & Architecture, chunk index \\
MobileLLM family holdout (\ref{exp:full}) & Chunks & Rank-64 coordinate decoder & Architecture graph \\
Llama-3.2-3B (\ref{exp:full}) & Chunks, $K{=}2{,}048$ & Graph encoder + HashGrid, family heads & Architecture graph \\
Controlled zoo (\ref{sec:pretrain-init}) & Chunks & CVAE & Architecture \\
\bottomrule
\end{tabular}
\end{table}

Table~\ref{tab:gen_cost} reports generator size and hardware. The LoRA zoo and the LoRA generators were trained on a TPU v6e with 8 chips; each LoRA generator is trained for 1,000 epochs on 155,694 chunks.
The full-model generators fit on a single 80GB GPU; multiple GPUs were used to reduce training time. Generator training is a one-time cost: a trained generator can initialize multiple target architectures, so we report it separately from downstream pre-training. Generating a checkpoint takes approximately 3--5 minutes with \textsc{Flow}, depending on target size and chunk batching, and under 60\,s for Llama-3.2-3B with the graph pipeline (Appendix~\ref{app:llama3b}).

\begin{table}[h]
\centering
\caption{\textbf{Experimental protocols.} Training chunk counts are approximate because tensors are chunked independently and final chunks may be padded. Ep.: maximum training epochs.}
\label{tab:protocols}
\scriptsize
\setlength{\tabcolsep}{3pt}
\begin{tabular}{@{}l >{\raggedright\arraybackslash}p{1.8cm} >{\raggedright\arraybackslash}p{2.1cm} r r >{\raggedright\arraybackslash}p{2.5cm} >{\raggedright\arraybackslash}p{1.1cm}@{}}
\toprule
Sec. & Source models & Target(s) & Chunk size & Train chunks & Generator training & Runs \\
\midrule
\ref{exp:lora} & 330 LoRAs, 22 models & 22 training models; Llama 1B/3B/8B & 16,384 & 156K & \textsc{Mapper}/CVAE/\textsc{Flow} 1K ep. & 3 seeds (held-out) \\
\ref{exp:full} pred. & MobileLLM-R1-140M & MobileLLM-R1-140M & 16,384 & 9K & \textsc{Mapper}/CVAE 10K ep.; \textsc{Flow} 4K ep., batch 64 & 3 samples \\
\ref{exp:full} morph. & App.~\ref{app:model_zoo} & OPT-1.3B, Pythia-1.4B & 16,384 & 100K & \textsc{Mapper}/CVAE 10K ep.; \textsc{Flow} 4K ep. & 1 seed \\
\ref{exp:full} MobileLLM & App.~\ref{app:model_zoo} & MobileLLM-R1-140M & 16,384 & 90K & \textsc{Mapper}/CVAE 10K ep.; \textsc{Flow} 4K ep. & 1 seed; 3 seeds (Tab.~\ref{tab:mobilellm_seeds}) \\
\ref{exp:full} 3B & Table~\ref{tab:scaler_models} & Llama-3.2-3B & 2,048 / 16,384 & 8--9M / 1.1M & Graph 1K ep.; \textsc{Flow} 4K ep. & 1 seed \\
\bottomrule
\end{tabular}
\end{table}
\begin{table}[h]
\centering
\caption{\textbf{Generator size and hardware.} --: not reported.}
\label{tab:gen_cost}
\small
\setlength{\tabcolsep}{4pt}
\begin{tabular}{@{}l l l l@{}}
\toprule
Sections & Generator & Trainable parameters & Hardware \\
\midrule
\ref{exp:lora} & \textsc{Mapper} & -- & TPU v6e (8 chips) \\
\ref{exp:lora} & CVAE & -- & TPU v6e (8 chips) \\
\ref{exp:lora} & \textsc{Flow} & -- & TPU v6e (8 chips) \\
\midrule
\ref{exp:full} & \textsc{Mapper} & 25M & 1--2 H100 \\
\ref{exp:full} & CVAE & 200M (100M enc., 100M dec.) & 1--2 H100 \\
\ref{exp:full} & \textsc{Flow} & 25M (19M conditioning) & 1--2 H100 \\
\ref{exp:full} (3B) & Graph enc.--dec. & 330M enc., 100M dec. & 4 H100 \\
\bottomrule
\end{tabular}
\end{table}

\section{LoRA Zoo and Full LoRA Results}
\label{app:lora}

\paragraph{Zoo.}
LoRA adapters simplify the problem while keeping architectural diversity. Table~\ref{tab:lora-zoo-models} lists the training and held-out models, and Table~\ref{tab:lora-zoo-data} the datasets and adapter training settings. One adapter is trained per model--dataset pair, with rank 8 on the \texttt{q\_proj} and \texttt{v\_proj} projections of all language-decoder layers. Neither the weights nor the adapters of the held-out Llama family (Llama-3.2-1B-Instruct, Llama-3.2-3B-Instruct, and Llama-3.1-8B-Instruct) are used to train the generator; for these models we report 12 checkpoints from step 0 to step 623. The generator is trained on the weights of these pre-trained adapters, collected per architecture and chunked with $K=16{,}384$, which yields 155,694 training chunks.

\begin{table}[h]
\centering
\caption{\textbf{LoRA zoo models.} Training and held-out models by family.}
\label{tab:lora-zoo-models}
\small
\setlength{\tabcolsep}{4pt}
\begin{tabular}{@{}l l >{\raggedright\arraybackslash}p{0.52\textwidth} r@{}}
\toprule
Role & Family & Checkpoints & \# \\
\midrule
\multirow{6}{*}{Training}
 & Qwen3   & Qwen3-0.6B, Qwen3-4B-Instruct-2507, Qwen3-14B & 3 \\
 & Qwen2.5 & Qwen2.5-\{0.5B, 3B, 7B\}-Instruct & 3 \\
 & OLMo    & Olmo-3-7B-Instruct, OLMo-2-0425-1B-Instruct, OLMo-2-1124-\{7B, 13B\}-Instruct & 4 \\
 & Gemma   & gemma-3-270m-it, gemma-7b-it, gemma-2-\{2b, 9b\}-it, gemma-4-12B-it & 5 \\
 & SmolLM2 & SmolLM2-\{135M, 360M, 1.7B\}-Instruct & 3 \\
 & LFM2.5  & LFM2.5-230M, LFM2.5-350M, LFM2.5-1.2B-Instruct, LFM2.5-2.6B & 4 \\
\cmidrule(l){2-4}
 & \multicolumn{2}{l}{Total} & 22 \\
\midrule
Held-out$^\ddagger$ & Llama & Llama-3.2-\{1B, 3B\}-Instruct, Llama-3.1-8B-Instruct & 3 \\
\bottomrule
\end{tabular}\\[2pt]
{\footnotesize $^\ddagger$Target dataset: HellaSwag.}
\end{table}

\begin{table}[h]
\centering
\caption{\textbf{LoRA zoo datasets and training settings.} One adapter is trained per model--dataset pair ($22 \times 15 = 330$ adapters).}
\label{tab:lora-zoo-data}
\small
\begin{minipage}[t]{0.44\textwidth}\vspace{0pt}
\centering
\setlength{\tabcolsep}{4pt}
\begin{tabular}{@{}l >{\raggedright\arraybackslash}p{0.63\linewidth}@{}}
\toprule
Domain & Datasets \\
\midrule
Commonsense & ARC-Easy, ARC-Challenge, BoolQ, OpenBookQA, PIQA, HellaSwag$^\dagger$, WinoGrande \\
Math        & Hendrycks MATH, MathQA, Math-IIO-68K-Mini, MuMath \\
Coding      & Glaive-Code-Assistant-v2, Python-Codes-25k, CodeAlpaca-20k, Code-74k-ShareGPT \\
\bottomrule
\end{tabular}\\[2pt]
{\footnotesize $^\dagger$Target dataset for the held-out Llama models.}
\end{minipage}\hfill
\begin{minipage}[t]{0.53\textwidth}\vspace{0pt}
\centering\footnotesize
\setlength{\tabcolsep}{3pt}
\begin{tabular}{@{}l l@{}}
\toprule
Setting & Value \\
\midrule
Training method          & SFT, completion-only \\
Target projections       & \texttt{q\_proj}, \texttt{v\_proj} \\
Layer coverage           & All decoder layers \\
Excluded modules         & Vision/audio towers, MM proj. \\
Rank / $\alpha$          & 8 / 16 \\
Dropout / bias           & 0 / none \\
Max.\ examples           & 5,000 per dataset \\
Epochs / LR              & 1 / $10^{-4}$ \\
Effective batch size     & 8 \\
Weights / adapters     & BF16 / FP32 \\
\bottomrule
\end{tabular}
\end{minipage}
\end{table}

\paragraph{In-distribution reconstruction.}
Table~\ref{tab:lora_indist} reports, for each of the 22 training models, HellaSwag accuracy on all 10,042 validation examples, the full evaluation set used as the test set for every HellaSwag result in this paper for the original adapter and for the adapters generated by \textsc{Mapper} and \textsc{Flow} (Section~\ref{exp:lora}). \textsc{Mapper} drops by more than 2 points on three models, with the largest drop on LFM2.5-2.6B. As with full-model weights (Section~\ref{exp:predictability}), the generative variant recovers function more reliably than direct mapping.

\begin{table}[h]
\centering
\caption{\textbf{In-distribution LoRA reconstruction.} HellaSwag accuracy (\%) on all 10,042 validation examples for the original adapter and the adapters generated by \textsc{Mapper} and \textsc{Flow}. $\Delta$: generated minus original (pp).}
\label{tab:lora_indist}
\small
\begin{tabular}{@{}l r r r r r@{}}
\toprule
Model & Original & \textsc{Mapper} & $\Delta$ & \textsc{Flow} & $\Delta$ \\
\midrule
Qwen3-0.6B             & 55.23 & 53.14 & $-$2.09 & 54.67 & $-$0.56 \\
Qwen3-4B-Instruct-2507 & 89.39 & 88.89 & $-$0.51 & 89.29 & $-$0.11 \\
Qwen3-14B              & 93.25 & 93.03 & $-$0.22 & 93.30 & $+$0.05 \\
Qwen2.5-0.5B           & 43.59 & 42.82 & $-$0.77 & 43.18 & $-$0.41 \\
Qwen2.5-3B             & 86.53 & 85.44 & $-$1.09 & 86.30 & $-$0.23 \\
Qwen2.5-7B             & 91.42 & 91.18 & $-$0.24 & 91.30 & $-$0.12 \\
OLMo-2-0425-1B         & 59.30 & 58.32 & $-$0.99 & 59.41 & $+$0.11 \\
OLMo-2-1124-7B         & 87.01 & 86.38 & $-$0.64 & 86.88 & $-$0.14 \\
OLMo-2-1124-13B        & 90.84 & 90.70 & $-$0.14 & 90.78 & $-$0.06 \\
Olmo-3-7B              & 85.13 & 84.71 & $-$0.42 & 85.01 & $-$0.12 \\
Gemma-3-270M           & 25.63 & 25.06 & $-$0.57 & 25.92 & $+$0.29 \\
Gemma-2-2B             & 84.66 & 83.90 & $-$0.77 & 84.71 & $+$0.05 \\
Gemma-7B               & 86.12 & 84.38 & $-$1.74 & 85.61 & $-$0.51 \\
Gemma-2-9B             & 94.48 & 94.42 & $-$0.06 & 94.49 & $+$0.01 \\
Gemma-4-12B            & 94.39 & 94.29 & $-$0.10 & 94.54 & $+$0.15 \\
SmolLM2-135M           & 24.40 & 24.49 & $+$0.09 & 24.20 & $-$0.20 \\
SmolLM2-360M           & 25.89 & 26.10 & $+$0.21 & 25.88 & $-$0.01 \\
SmolLM2-1.7B           & 60.60 & 58.16 & $-$2.44 & 60.43 & $-$0.17 \\
LFM2.5-230M            & 27.62 & 28.72 & $+$1.10 & 27.78 & $+$0.16 \\
LFM2.5-350M            & 32.13 & 32.76 & $+$0.64 & 32.32 & $+$0.20 \\
LFM2.5-1.2B            & 61.20 & 61.00 & $-$0.20 & 61.00 & $-$0.20 \\
LFM2.5-2.6B            & 75.39 & 71.02 & $-$4.37 & 74.96 & $-$0.44 \\
\bottomrule
\end{tabular}
\end{table}

\paragraph{Held-out family: step-by-step analysis.}
Table~\ref{tab:lora-cross-arch} reports HellaSwag accuracy at every checkpoint for the held-out Llama models of Figure~\ref{fig:lora-cross-arch}, as the mean and standard deviation over three seeds. Because HellaSwag is among the training datasets, this setting tests an unseen architecture family on a seen task. At step 0, the generated adapters are within 0.22 points of random initialization, so the gain arises during fine-tuning. The gain over random initialization is largest early: at step 56, \textsc{Flow} and \textsc{Mapper} improve by 7.07 and 7.26 points on 1B, 30.10 and 30.23 on 3B, and 6.86 and 5.44 on 8B. Both exceed the final accuracy of random initialization before training ends, at step 169 on 1B, step 226 on 3B, and steps 339 (\textsc{Flow}) and 396 (\textsc{Mapper}) on 8B. The $\pm1$ standard deviation bands of both generated initializations are separated from those of random initialization at every step after 0 on 1B and 3B, and on 8B at step 56 and from step 396 onward. \textsc{Flow} and \textsc{Mapper} differ by at most 1.02, 0.33, and 1.42 points on 1B, 3B, and 8B. The gain at step 623 decreases as model size increases, and the generated adapters, although a good initialization for LoRA fine-tuning, still require additional tuning.

\begin{table}[h]
\centering
\caption{\textbf{Transfer to the held-out Llama family.} HellaSwag accuracy (\%) at each fine-tuning step, mean $\pm$ standard deviation over seeds 11, 123, and 777. Best mean per model and step in bold. $\Delta_{623}$: gain of the mean over random initialization at the final step.}
\label{tab:lora-cross-arch}
\resizebox{\textwidth}{!}{%
\begin{tabular}{@{}r ccc ccc ccc@{}}
\toprule
 & \multicolumn{3}{c}{Llama-3.2-1B-Instruct} & \multicolumn{3}{c}{Llama-3.2-3B-Instruct} & \multicolumn{3}{c}{Llama-3.1-8B-Instruct} \\
\cmidrule(lr){2-4}\cmidrule(lr){5-7}\cmidrule(l){8-10}
Step & Random & \textsc{Flow} & \textsc{Mapper} & Random & \textsc{Flow} & \textsc{Mapper} & Random & \textsc{Flow} & \textsc{Mapper} \\
\midrule
0 & 26.55{\scriptsize$\pm$0.00} & \textbf{26.77}{\scriptsize$\pm$0.09} & 26.49{\scriptsize$\pm$0.02} & 32.81{\scriptsize$\pm$0.00} & 32.81{\scriptsize$\pm$0.14} & \textbf{32.84}{\scriptsize$\pm$0.06} & 37.95{\scriptsize$\pm$0.00} & \textbf{38.13}{\scriptsize$\pm$0.08} & 38.05{\scriptsize$\pm$0.00} \\
56 & 31.78{\scriptsize$\pm$1.41} & 38.85{\scriptsize$\pm$5.23} & \textbf{39.04}{\scriptsize$\pm$5.50} & 46.62{\scriptsize$\pm$5.99} & 76.72{\scriptsize$\pm$2.73} & \textbf{76.85}{\scriptsize$\pm$2.12} & 81.35{\scriptsize$\pm$3.48} & \textbf{88.21}{\scriptsize$\pm$1.47} & 86.79{\scriptsize$\pm$1.05} \\
113 & 37.00{\scriptsize$\pm$1.48} & 53.11{\scriptsize$\pm$1.40} & \textbf{53.26}{\scriptsize$\pm$2.02} & 69.32{\scriptsize$\pm$3.05} & 82.49{\scriptsize$\pm$0.39} & \textbf{82.82}{\scriptsize$\pm$0.46} & 87.55{\scriptsize$\pm$0.57} & 88.67{\scriptsize$\pm$2.81} & \textbf{89.70}{\scriptsize$\pm$0.81} \\
169 & 45.40{\scriptsize$\pm$0.32} & \textbf{59.05}{\scriptsize$\pm$2.01} & 58.03{\scriptsize$\pm$1.75} & 79.04{\scriptsize$\pm$0.80} & 84.53{\scriptsize$\pm$0.82} & \textbf{84.56}{\scriptsize$\pm$1.28} & 88.04{\scriptsize$\pm$1.41} & 89.30{\scriptsize$\pm$1.81} & \textbf{89.95}{\scriptsize$\pm$1.81} \\
226 & 47.89{\scriptsize$\pm$1.47} & \textbf{61.42}{\scriptsize$\pm$0.95} & 61.14{\scriptsize$\pm$1.10} & 81.10{\scriptsize$\pm$0.90} & \textbf{86.16}{\scriptsize$\pm$0.37} & 85.89{\scriptsize$\pm$0.58} & 89.69{\scriptsize$\pm$0.26} & 90.23{\scriptsize$\pm$0.80} & \textbf{90.74}{\scriptsize$\pm$0.66} \\
283 & 50.71{\scriptsize$\pm$1.57} & \textbf{65.17}{\scriptsize$\pm$1.14} & 64.40{\scriptsize$\pm$0.82} & 82.50{\scriptsize$\pm$0.30} & 86.76{\scriptsize$\pm$0.23} & \textbf{86.89}{\scriptsize$\pm$0.78} & 90.71{\scriptsize$\pm$0.31} & \textbf{91.37}{\scriptsize$\pm$0.35} & 91.29{\scriptsize$\pm$0.21} \\
339 & 52.74{\scriptsize$\pm$1.24} & \textbf{65.71}{\scriptsize$\pm$1.78} & 65.61{\scriptsize$\pm$2.32} & 82.17{\scriptsize$\pm$0.84} & \textbf{87.03}{\scriptsize$\pm$0.80} & 86.81{\scriptsize$\pm$0.69} & 90.67{\scriptsize$\pm$0.19} & \textbf{91.90}{\scriptsize$\pm$0.62} & 91.42{\scriptsize$\pm$0.56} \\
396 & 54.98{\scriptsize$\pm$0.54} & \textbf{67.68}{\scriptsize$\pm$1.04} & 67.61{\scriptsize$\pm$0.83} & 83.42{\scriptsize$\pm$0.78} & \textbf{88.21}{\scriptsize$\pm$0.25} & 88.04{\scriptsize$\pm$0.30} & 91.28{\scriptsize$\pm$0.28} & 92.41{\scriptsize$\pm$0.23} & \textbf{92.65}{\scriptsize$\pm$0.27} \\
453 & 56.19{\scriptsize$\pm$0.41} & \textbf{68.82}{\scriptsize$\pm$0.24} & 68.55{\scriptsize$\pm$0.08} & 84.54{\scriptsize$\pm$0.57} & \textbf{88.28}{\scriptsize$\pm$0.20} & 88.26{\scriptsize$\pm$0.22} & 91.33{\scriptsize$\pm$0.26} & \textbf{93.13}{\scriptsize$\pm$0.57} & 93.12{\scriptsize$\pm$0.50} \\
509 & 57.59{\scriptsize$\pm$0.72} & \textbf{69.94}{\scriptsize$\pm$0.92} & 69.73{\scriptsize$\pm$0.65} & 84.68{\scriptsize$\pm$0.53} & 88.73{\scriptsize$\pm$0.12} & \textbf{88.75}{\scriptsize$\pm$0.05} & 91.54{\scriptsize$\pm$0.26} & 93.19{\scriptsize$\pm$0.59} & \textbf{93.26}{\scriptsize$\pm$0.55} \\
566 & 57.67{\scriptsize$\pm$0.68} & \textbf{70.17}{\scriptsize$\pm$0.78} & 69.82{\scriptsize$\pm$0.52} & 84.67{\scriptsize$\pm$0.49} & 88.84{\scriptsize$\pm$0.08} & \textbf{88.88}{\scriptsize$\pm$0.16} & 91.71{\scriptsize$\pm$0.22} & 93.42{\scriptsize$\pm$0.50} & \textbf{93.50}{\scriptsize$\pm$0.46} \\
623 & 57.79{\scriptsize$\pm$0.67} & \textbf{70.14}{\scriptsize$\pm$0.69} & 69.92{\scriptsize$\pm$0.58} & 84.72{\scriptsize$\pm$0.52} & 88.77{\scriptsize$\pm$0.10} & \textbf{88.92}{\scriptsize$\pm$0.22} & 91.76{\scriptsize$\pm$0.19} & 93.44{\scriptsize$\pm$0.47} & \textbf{93.52}{\scriptsize$\pm$0.42} \\
\midrule
$\Delta_{623}$ & & $+$12.35 & $+$12.13 & & $+$4.05 & $+$4.20 & & $+$1.68 & $+$1.76 \\
\bottomrule
\end{tabular}}
\end{table}

\section{Full-Model Zoo}
\label{app:model_zoo}

Table~\ref{tab:fullmodel_zoo} lists the pre-trained checkpoints used to train and evaluate \ours on full model weights. In Section~\ref{exp:full}, all checkpoints are open-weight decoder-only Transformers from the Hugging Face Hub in their publicly released pre-trained form, except Phi-3-mini, for which the instruction-tuned release is used (Table~\ref{tab:scaler_models}). Table~\ref{tab:scaler_models} gives the Hugging Face identifiers of the seven source models of the 3B experiment, which span six families and 360M--3.8B parameters; the target, Llama-3.2-3B, is a 28-layer GQA model. Section~\ref{sec:pretrain-init} uses models that we pre-train ourselves (Table~\ref{tab:zoo}).

\begin{table}[h]
\centering
\caption{\textbf{Full-model zoo.} Generator training models and evaluated targets for each full-model experiment.}
\label{tab:fullmodel_zoo}
\small
\setlength{\tabcolsep}{4pt}
\begin{tabular}{@{}l >{\raggedright\arraybackslash}p{0.47\textwidth} >{\raggedright\arraybackslash}p{0.33\textwidth}@{}}
\toprule
Section & Generator training models & Target(s) \\
\midrule
\ref{exp:full} Predictability & MobileLLM-R1-140M-base & MobileLLM-R1-140M-base \\
\ref{exp:full} Morphisms & Pythia-410M, OPT-350M, MobileLLM-R1-360M-base, Qwen3-0.6B-Base & OPT-1.3B ($G_{\text{stack}}^{\uparrow}$-direct from OPT-350M); Pythia-1.4B (HyperCloning from Pythia-410M) \\
\ref{exp:full} Held-out MobileLLM & MobileLLM-R1-360M-base, SmolLM2-360M, SmolLM2-135M, Qwen3-0.6B-Base & MobileLLM-R1-140M-base \\
\ref{exp:full} 3B scale & Seven models (Table~\ref{tab:scaler_models}) & Llama-3.2-3B \\
\ref{sec:pretrain-init} Pre-training & Eight models (Table~\ref{tab:zoo}) & GPT-small; U4 \\
App.~\ref{exp:ablation_alignment} Alignment ablation & MobileLLM-R1-140M-base, SmolLM2-135M, Gemma-3-270M & MobileLLM-R1-140M-base \\
\bottomrule
\end{tabular}
\end{table}

\begin{table}[t]
\centering
\caption{Model set used for architecture-embedding and scaling analysis.}
\label{tab:scaler_models}
\small
\setlength{\tabcolsep}{4pt}
\begin{tabular}{ll}
\toprule
Model family & Hugging Face model ID \\
\midrule
Aya-Tiny-3B & \texttt{CohereLabs/tiny-aya-base} \\
SmolLM3-3B & \texttt{HuggingFaceTB/SmolLM3-3B-Base} \\
Qwen2.5-3B & \texttt{Qwen/Qwen2.5-3B} \\
Granite-4.0-micro & \texttt{ibm-granite/granite-4.0-micro-base} \\
Phi-3-mini & \texttt{microsoft/Phi-3-mini-128k-instruct} \\
MobileLLM-1.5B & \texttt{facebook/MobileLLM-1.5B} \\
MobileLLM-360M & \texttt{facebook/MobileLLM-R1-360M-base} \\
\bottomrule
\end{tabular}

\end{table}

\paragraph{Pre-training from generated initializations.}
The generator of Section~\ref{sec:pretrain-init} is trained on the eight models of Table~\ref{tab:zoo}, each pre-trained for 10B tokens, with 7--14 layers, widths 704--1024, and 89.7M--203.7M parameters; the table reports each model's loss at 10B tokens. Weights are split into chunks of 16,384 parameters, giving 64,758 training chunks. Neither target is used to train the generator. GPT-small has the same configuration as F1-XL (12 layers, width 768, 12 heads); it is held out as a target run, initialized by the generator and pre-trained separately, and tests longer training rather than transfer to a new configuration. GPT-small is pre-trained for 10B tokens, with checkpoints every 1B. U4 (12L $\times$ 1536W $\times$ 24H, 418.7M) is an unseen (U) configuration, wider (1536 vs.\ 1024) and larger (418.7M vs.\ 203.7M) than any source model; it is pre-trained for 5B tokens (learning rate $3\times10^{-4}$, seed 111), with checkpoints every 0.5B. On GPT-small we compare \textsc{Mapper} and \textsc{Flow} against random initialization; on U4 we compare \textsc{Flow} against random initialization and HyperCloning. The earlier full-model runs stop at 1B tokens or less, and their held-out targets are expansions of source models or belong to a source family; this experiment tests longer pre-training and a larger, unseen target configuration. These experiments were run on the same TPU v6e server (8 chips) as the LoRA experiments.

\begin{table}[h]
\centering
\caption{\\textbf{Controlled zoo.} R: random configurations; F1--F5: five configuration groups, each at sizes S, M, L, and XL; U: unseen configurations. Bold: the eight models used to train the generator, with training loss at 10B tokens; $^{\ddagger}$target of Section~\ref{sec:pretrain-init}; the other target, GPT-small, has the configuration of F1-XL. All models share head dimension 64, MLP width $4\times$ hidden, a 50,257-token vocabulary, a 1,024-token context, and tied embeddings.}
\label{tab:zoo}
\scriptsize
\setlength{\tabcolsep}{3.5pt}
\begin{tabular}{lrrrrr@{\hspace{12pt}}lrrrrr}
\toprule
Model & L & Width & Heads & Params & Loss & Model & L & Width & Heads & Params & Loss \\
\midrule
F1-S & 1 & 192 & 3 & 10.29M & -- & F5-M & 2 & 320 & 5 & 18.88M & -- \\
F1-M & 5 & 384 & 6 & 28.56M & -- & F5-L & 8 & 448 & 7 & 42.29M & -- \\
F1-L & 8 & 576 & 9 & 61.45M & -- & F5-XL & 8 & 704 & 11 & 83.76M & -- \\
\textbf{F1-XL} & 12 & 768 & 12 & 124.44M & 3.0238 & R1 & 3 & 256 & 4 & 15.50M & -- \\
F2-S & 11 & 128 & 2 & 8.75M & -- & R2 & 6 & 384 & 6 & 30.34M & -- \\
F2-M & 7 & 320 & 5 & 25.04M & -- & R3 & 4 & 512 & 8 & 38.87M & -- \\
F2-L & 9 & 512 & 8 & 54.63M & -- & R4 & 11 & 448 & 7 & 49.53M & -- \\
\textbf{F2-XL} & 10 & 768 & 12 & 110.26M & 3.0585 & R5 & 7 & 576 & 9 & 57.46M & -- \\
F3-S & 7 & 128 & 2 & 7.95M & -- & R6 & 10 & 640 & 10 & 82.06M & -- \\
F3-M & 5 & 320 & 5 & 22.58M & -- & \textbf{R7} & 9 & 768 & 12 & 103.18M & 3.0911 \\
F3-L & 5 & 576 & 9 & 49.48M & -- & \textbf{R8} & 14 & 768 & 12 & 138.62M & 2.9775 \\
\textbf{F3-XL} & 7 & 832 & 13 & 100.89M & 3.1321 & \textbf{R9} & 12 & 896 & 14 & 161.70M & 2.9578 \\
F4-S & 3 & 128 & 2 & 7.16M & -- & \textbf{R10} & 12 & 1024 & 16 & 203.67M & 2.8932 \\
F4-M & 3 & 320 & 5 & 20.11M & -- & U1 & 24 & 768 & 12 & 209.49M & -- \\
F4-L & 9 & 448 & 7 & 44.70M & -- & U2 & 16 & 768 & 12 & 152.79M & -- \\
\textbf{F4-XL} & 9 & 704 & 11 & 89.71M & 3.1172 & U3 & 14 & 832 & 13 & 159.11M & -- \\
F5-S & 1 & 128 & 2 & 6.76M & -- & U4$^{\ddagger}$ & 12 & 1536 & 24 & 418.75M & -- \\
\bottomrule
\end{tabular}
\end{table}


\section{Additional Full-Model Results}
\label{app:additional_results}
\begin{figure}[tbp]
    \centering
    \includegraphics[width=0.85\columnwidth]{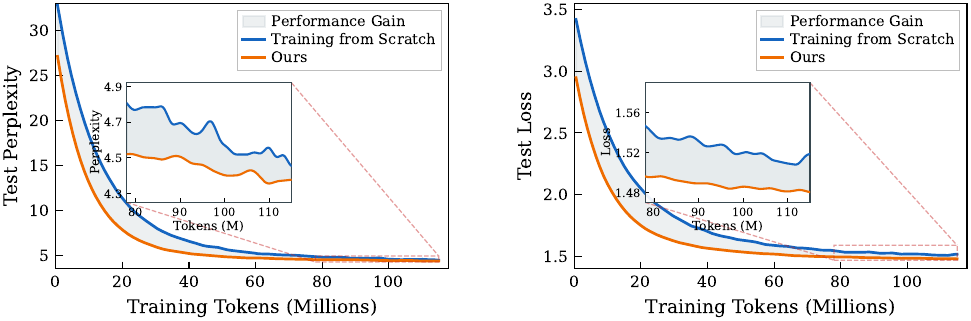}
    \caption{Test perplexity and test loss of MobileLLM-R1-140M from random initialization and from \ours Flow version. \ours achieves 3.29\% lower perplexity and 2.39\% lower loss. The plot shows an initial segment of the 1B-token run.}
    \label{fig:training_metrics}
    \vspace{-0.15in}
\end{figure}

\begin{figure}[t]
    \centering
    \includegraphics[width=\textwidth]{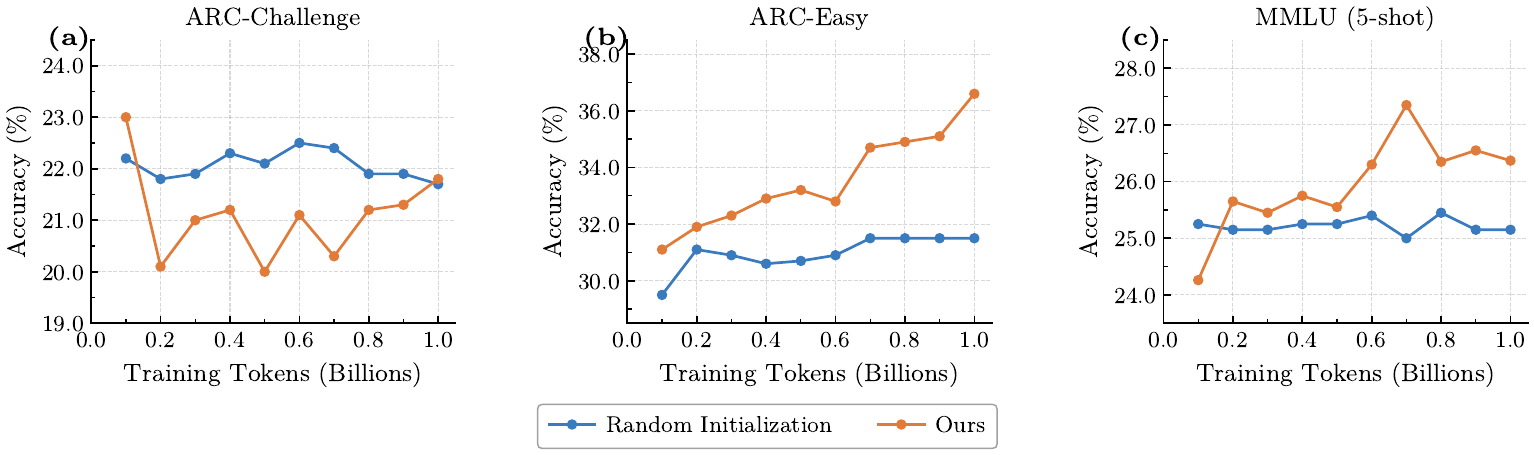}
    \caption{%
        Downstream evaluation throughout pre-training on a fixed 1B-token compute budget.
        \textbf{(a)} ARC-Challenge, \textbf{(b)} ARC-Easy, and \textbf{(c)} MMLU (5-shot) accuracy
        are reported at regular checkpoints for both random initialization and \ours.
    }
    \label{fig:eval_curves}
\end{figure}


\paragraph{Downstream results on the held-out MobileLLM architecture.}
Table~\ref{tab:downstream_results} summarizes the downstream results of Section~\ref{subsec:generalization_unseen} (seed 42): final ARC-Challenge and ARC-Easy accuracy and peak MMLU (5-shot) accuracy for \ours and random initialization.

\paragraph{Three-seed replication on the held-out MobileLLM architecture.}
To measure run-to-run variability, we repeat the pre-training of Section~\ref{subsec:generalization_unseen} with seeds 111, 123, and 412 and evaluate MMLU (5-shot) and ARC (25-shot) after 1B tokens (Table~\ref{tab:mobilellm_seeds}). The largest difference is on ARC-Easy, where \ours has a higher mean accuracy than random initialization (35.41 vs.\ 33.61 acc; 34.43 vs.\ 32.80 acc\_norm). ARC-Challenge accuracy is identical in mean (16.81), and MMLU remains close to chance for both initializations (25.64 vs.\ 25.28).

\begin{table}[h]
\centering
\caption{\textbf{Held-out MobileLLM architecture: three-seed replication.} Accuracy (\%) of MobileLLM-R1-140M after 1B tokens of pre-training on SlimPajama-6B from random initialization and from \ours, for seeds 111, 123, and 412. MMLU is 5-shot; ARC is 25-shot.}
\label{tab:mobilellm_seeds}
\small
\setlength{\tabcolsep}{5pt}
\begin{tabular}{@{}l l c c c c@{}}
\toprule
Benchmark & Initialization & Seed 111 & Seed 123 & Seed 412 & Mean $\pm$ std \\
\midrule
MMLU (acc)             & Random & 25.30 & 25.04 & 25.52 & 25.28 $\pm$ 0.24 \\
                       & \ours  & 25.66 & 25.72 & 25.54 & 25.64 $\pm$ 0.09 \\
\midrule
ARC-Challenge (acc)    & Random & 16.04 & 16.89 & 17.49 & 16.81 $\pm$ 0.73 \\
                       & \ours  & 16.47 & 16.72 & 17.24 & 16.81 $\pm$ 0.39 \\
ARC-Challenge (acc\_norm) & Random & 20.48 & 20.73 & 21.59 & 20.93 $\pm$ 0.58 \\
                       & \ours  & 20.65 & 21.59 & 21.93 & 21.39 $\pm$ 0.66 \\
\midrule
ARC-Easy (acc)         & Random & 33.04 & 33.88 & 33.92 & 33.61 $\pm$ 0.50 \\
                       & \ours  & 36.91 & 34.68 & 34.64 & 35.41 $\pm$ 1.30 \\
ARC-Easy (acc\_norm)   & Random & 31.99 & 33.21 & 33.21 & 32.80 $\pm$ 0.70 \\
                       & \ours  & 35.06 & 34.55 & 33.67 & 34.43 $\pm$ 0.70 \\
\bottomrule
\end{tabular}
\end{table}

\begin{figure}[h]
\centering
\includegraphics[width=0.6\textwidth,height=4.5cm]{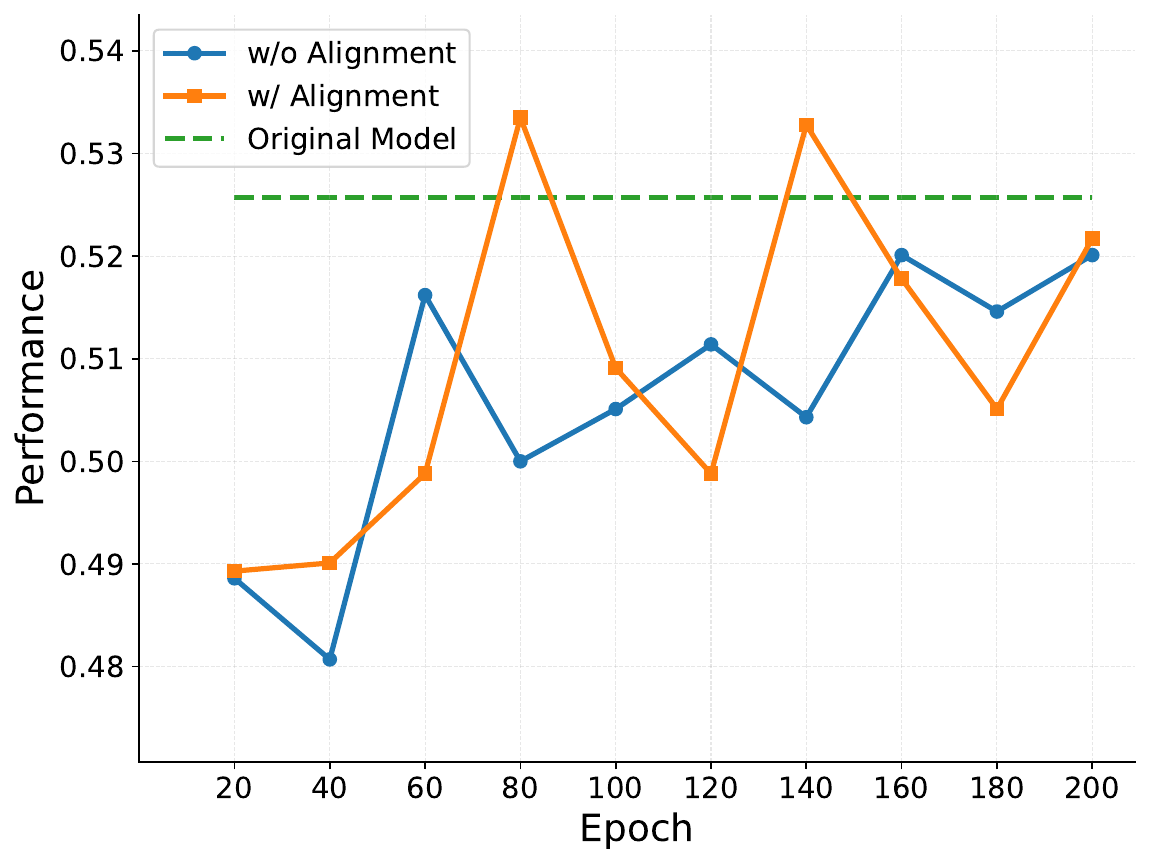}
\caption{Winogrande accuracy of the generated \texttt{MobileLLM-R1-140M} across training epochs, with and without latent alignment regularization. The dashed line marks the original model.}
\label{fig:ablation_alignment}
\end{figure}

\paragraph{Ablation on latent alignment.}
\label{exp:ablation_alignment}We ablate latent alignment on MobileLLM-R1-140M (Figure~\ref{fig:ablation_alignment}); within the alignment objective, the Barlow Twins term adds negligible effect over InfoNCE, and we use latent alignment by default. With MSE alone, the Winogrande accuracy of the generated MobileLLM-R1-140M plateaus below that of the original model (dashed line). With latent alignment, the generated model recovers more of the original accuracy and exceeds it at epochs 80 and 140.

\section{Architecture Graph Construction}
\label{app:graph_details}

Each model is represented as a typed graph $\mathcal{G}=(\mathcal{V},\mathcal{E},\tau)$ with three node types and nine edge types that capture the relational structure of a decoder-only Transformer.

\paragraph{Node types.}
The graph contains (i)~a single \textsc{global} node representing the model, (ii)~one \textsc{layer} node per transformer block, and (iii)~one \textsc{tensor} node per non-bias parameter. Each tensor node is assigned a \emph{role} $r\in\{\text{q, k, v, o, q\_norm, k\_norm, gate, up, down, input\_norm, post\_attn\_norm, final\_norm, embed, lm\_head}\}$ and a \emph{family} $f\in\{\text{structural, attn\_proj, mlp\_proj, norm, embed\_head}\}$ by pattern-matching on the Hugging Face parameter name (14~roles, 5~families).

\paragraph{Edge types.}
Nine bidirectional edge types encode:
(1)~\textsc{global\_layer}\,/\,\textsc{layer\_tensor}: hierarchical containment;
(2)~\textsc{depth\_same\_role}: same-role tensors in consecutive layers;
(3)~\textsc{attn\_intra}: all pairs among Q,\,K,\,V,\,O within a layer;
(4)~\textsc{mlp\_intra}: gate$\leftrightarrow$up, gate$\leftrightarrow$down, up$\leftrightarrow$down;
(5)~\textsc{embed\_global}\,/\,\textsc{lm\_head\_global}\,/\,\textsc{final\_norm\_head}: head connections;
(6)~\textsc{tie}: embed$\leftrightarrow$lm\_head when weights are shared.

\paragraph{Node features.}
Each node $v_i$ carries a 14-dimensional numeric feature vector (normalized layer depth, log-scaled shape, architecture scalars $H/M$, $I/M$, $V/M$, head counts, tie flag), a learnable 64-dimensional role embedding, and a 32-dimensional family embedding, concatenated and projected to $\mathbb{R}^{d_g}$ by a two-layer MLP before message passing.

\paragraph{Relational graph attention.}
Let $\tau_{ij}=\tau_E(e_{ij})$ denote the relation type of edge $e_{ij}=(v_j,v_i)$. Each R-GAT layer computes multi-head attention with edge-type-specific key and value matrices $\mathbf{W}_K^{(\tau_{ij})},\mathbf{W}_V^{(\tau_{ij})}\in\mathbb{R}^{d_g\times d_g}$ and a learned scalar bias $b_{\tau_{ij}}^{(a)}$ per head~$a$. Attention weights use a segment softmax over edges sharing the same destination node, followed by a residual connection, LayerNorm, and a SiLU feed-forward block. We use $N_\ell=16$ layers, $d_g=1024$, and $H=16$ heads for 3B-scale experiments, and $N_\ell=6$ at smaller scales.

\paragraph{Per-tensor metadata encoder.}
A 7-dimensional vector $\mathbf{m}_i = [\text{rows}/M,\;\text{cols}/M,\;\ell/(L{-}1),\;\mathbb{1}_{2D},\;\mathbb{1}_{1D},\;\log(n{+}1)/\log(M^2),\;\mathbb{1}_{\text{tied}}]$ is processed by a two-layer MLP to produce $\mathbf{e}_i^{\text{meta}}\in\mathbb{R}^{64}$.

\paragraph{Chunk position encoding.}
Each chunk position~$k$ is encoded as a 32-dimensional vector: (i)~4 basic features (normalized chunk index, start and end offsets, valid fraction); (ii)~8 row and column coordinates for 2D tensors; (iii)~20 sinusoidal features at frequencies $2^0,\ldots,2^9$.

\section{Implementation Details}
\label{app:implementation}

\subsection{Weight Chunking and Metadata}
\label{app:chunks}
Each parameter tensor $\mathbf{W}\in\mathbb{R}^{r\times c}$ is serialized row-major and partitioned into contiguous chunks of $K$ scalars (final chunk zero-padded), yielding $S=\lceil rc/K\rceil$ chunks per tensor. We use $K=2{,}048$ for the graph pipeline and $K=16{,}384$ for the CVAE and LoRA experiments. Each chunk carries the 32-dimensional positional descriptor of Appendix~\ref{app:graph_details}. The table below shows the layer-level metadata used for conditioning for the first layers of MobileLLM.

\begin{table}[t]
\centering
\caption{Layer-level metadata used for conditioning: first 15 rows from MobileLLM-360M.}
\label{tab:app_metadata5}
\resizebox{\textwidth}{!}{%
\begin{tabular}{llll}
\toprule
Layer Name & Layer Type & Description & Shape \\
\midrule
model.embed\_tokens & Embedding & Embedding: vocab 32000, dim 1152 & $32000\times1152$ \\
model.layers.0.self\_attn.q\_proj & Linear & Linear: $1152\to1152$ & $1152\times1152$ \\
model.layers.0.self\_attn.k\_proj & Linear & Linear: $1152\to384$ & $384\times1152$ \\
model.layers.0.self\_attn.v\_proj & Linear & Linear: $1152\to384$ & $384\times1152$ \\
model.layers.0.self\_attn.o\_proj & Linear & Linear: $1152\to1152$ & $1152\times1152$ \\
model.layers.0.mlp.gate\_proj & Linear & Linear: $1152\to3072$ & $3072\times1152$ \\
model.layers.0.mlp.up\_proj & Linear & Linear: $1152\to3072$ & $3072\times1152$ \\
model.layers.0.mlp.down\_proj & Linear & Linear: $3072\to1152$ & $1152\times3072$ \\
model.layers.0.input\_layernorm & LlamaRMSNorm & RMSNorm over last dimension & $1152$ \\
model.layers.0.post\_attention\_layernorm & LlamaRMSNorm & RMSNorm over last dimension & $1152$ \\
model.layers.1.self\_attn.q\_proj & Linear & Linear: $1152\to1152$ & $1152\times1152$ \\
model.layers.1.self\_attn.k\_proj & Linear & Linear: $1152\to384$ & $384\times1152$ \\
model.layers.1.self\_attn.v\_proj & Linear & Linear: $1152\to384$ & $384\times1152$ \\
model.layers.1.self\_attn.o\_proj & Linear & Linear: $1152\to1152$ & $1152\times1152$ \\
model.layers.1.mlp.gate\_proj & Linear & Linear: $1152\to3072$ & $3072\times1152$ \\
\bottomrule
\end{tabular}%
}
\end{table}

\subsection{HashGrid Positional Memory}
\label{app:hashgrid}
The graph encoder operates at tensor-node granularity and cannot resolve intra-tensor position. We therefore augment the conditioning signal with a multi-resolution hash grid~\citep{mueller2022instant} that provides per-chunk positional memory without additional per-model parameters.

\paragraph{Coordinates.}
Each chunk is mapped to three scalars in $[0,1]$ encoding intra-tensor position, layer depth, and row dimension:
\begin{equation}
  x_c = \frac{k}{\max(S{-}1,1)},\quad
  x_\ell = \frac{\ell}{\max(L{-}1,1)},\quad
  x_s = \frac{\log(r{+}1)}{\log(32769)}.
\end{equation}

\paragraph{Encoding.}
The grid uses $N_{\text{lev}}=8$ resolution levels with $F=8$ features per level ($d_{\text{hash}}=64$). Level~$i$ has resolution $\lfloor b^i r_{\min}\rfloor$ with $r_{\min}=8$, $r_{\max}=512$, and $b=\exp(\log(r_{\max}/r_{\min})/(N_{\text{lev}}{-}1))$. Each level indexes a table of $T=2^{19}$ entries via
\begin{equation}
  h(x_i,y_i,z_i) = \bigl[(x_i\cdot\pi_1)\oplus(y_i\cdot\pi_2)\oplus(z_i\cdot\pi_3)+\delta\bigr]\bmod T,
\end{equation}
where $\pi_1,\pi_2,\pi_3$ are large primes and $\delta=(f_{\text{id}}\cdot 37 + r_{\text{id}}\cdot 1009) + i\cdot 2053$ is a deterministic per-(family, role, level) offset. Features are trilinearly interpolated over the eight surrounding cells.

\paragraph{Integration.}
The hash feature $\mathbf{g}_i\in\mathbb{R}^{64}$ is concatenated with the graph embedding $\mathbf{h}_i$, metadata embedding $\mathbf{e}_i^{\text{meta}}$, and positional descriptor $\mathbf{p}_i$:
\begin{align}
  \mathbf{z}_i &= \mathrm{FamilyLatentHead}\bigl([\mathbf{h}_i \| \mathbf{e}_i^{\text{meta}} \| \mathbf{p}_i \| \mathbf{g}_i]\bigr), \\
  \hat{\mathbf{w}}_i &= \mathrm{RowDecoder}\bigl([\mathbf{z}_i \| \mathbf{e}_i^{\text{meta}} \| \mathbf{p}_i \| \mathbf{g}_i]\bigr).
\end{align}
Family-specific heads are instantiated for \texttt{attn\_proj}, \texttt{mlp\_proj}, and \texttt{embed\_head}; normalization vectors use a shared \texttt{NormVectorHead}. The hash grid contributes $8\times 524{,}288\times 8=33.6$\,M parameters.

\subsection{Conditional VAE}
\label{app:cvae-details}
The conditional VAE uses a ViT-style architecture operating on $16{,}384$-dimensional weight chunks, treated internally as sequences of 512 tokens embedded at dimension 768. The encoder and decoder are 3-block transformer stacks with 8 heads and MLP expansion ratio 4.0. The latent space has dimension 512, represented as 32 latent tokens. Architectural metadata is encoded by a \texttt{ConfigEncoder} built on \texttt{sentence-transformers/all-MiniLM-L6-v2} (maximum length 256), producing a 768-dimensional conditioning vector through a learnable projection from a 1024-dimensional base embedding.

The training objective combines MSE reconstruction, the VAE KL divergence, and a symmetric InfoNCE alignment loss between latent codes and conditioning embeddings. An optional Barlow Twins regularizer~\citep{barlow} ($\lambda_{\text{BT}}=0.01$) had negligible additional effect in our experiments (Appendix~\ref{exp:ablation_alignment}). The model is trained with AdamW at learning rate $2.5\times10^{-5}$.

\subsection{Training Setup}
\label{app:training}

\paragraph{Graph-pipeline training.}
The generator is trained on seven open-weight LLMs: \texttt{CohereLabs/tiny-aya-base}, \texttt{SmolLM3-3B-Base}, \texttt{Qwen2.5-3B}, \texttt{granite-4.0-micro}, \texttt{Phi-3-mini}, \texttt{MobileLLM-1.5B}, and \texttt{MobileLLM-R1-360M}. Weights are streamed per tensor from safetensors shards without loading full checkpoints into memory. Each training step samples 32 attention, 32 MLP, 8 normalization, and 4 embedding nodes per model, with 16 chunks per matrix node and 64 per embedding node. The loss is
\begin{equation}
  \mathcal{L} = \alpha(\mathcal{L}_1 + 0.1\,\mathcal{L}_2) + \lambda\,\mathcal{L}_{\text{stat}},
  \label{eq:graph_loss}
\end{equation}
where $\mathcal{L}_{\text{stat}}=|\mu_{\text{pred}}{-}\mu_{\text{tgt}}| + |\sigma_{\text{pred}}{-}\sigma_{\text{tgt}}|$, $\alpha=5.0$, and $\lambda$ is annealed from 0 to 0.1 over the first 100 epochs. Optimizer: AdamW ($\eta=2\times10^{-4}$, $\beta=(0.9,0.95)$, weight decay $10^{-2}$, gradient clip 1.0).

\paragraph{Morphism comparison.}
All runs of Section~\ref{exp:baselines} are pre-trained on the same SlimPajama subset (Table~\ref{tab:slimpajama_proportions}) for approximately 1B tokens under matched optimization settings.

\paragraph{Downstream pre-training.}
All MobileLLM-R1-140M runs use the same setup, with identical hyperparameters and data ordering for generated and randomly initialized models: SlimPajama-6B corpus (Table~\ref{tab:slimpajama_proportions}), context length $2{,}048$, total budget $10^9$ tokens, micro-batch $8\times4$ gradient-accumulation steps ($65{,}536$ tokens per update), AdamW ($\eta=5\times10^{-4}$, weight decay 0.1, $\beta=(0.9,0.999)$, $\epsilon=10^{-8}$, gradient clip 1.0), cosine schedule with a 10\,M-token warmup, a single H100 GPU with \texttt{bfloat16} mixed precision, and seed 42 (seeds 111, 123, and 412 for the replication in Table~\ref{tab:mobilellm_seeds}). Checkpoints are saved every $10^8$ tokens.

\begin{table}[t]
\centering
\caption{\textbf{Pre-training data source composition.} Data source proportions for the full SlimPajama-627B corpus and the 6B-token pre-training subset used after initialization.}
\label{tab:slimpajama_proportions}

\begin{tabular}{lcc}
    \toprule
    \textbf{Data Source} & \textbf{SlimPajama-627B (\%)} & \textbf{SlimPajama-6B (\%)} \\
    \midrule
    CommonCrawl & 52.2 & 54.1 \\
    C4 & 26.7 & 28.7 \\
    GitHub & 5.2 & 4.2 \\
    Books & 4.2 & 3.7 \\
    ArXiv & 4.6 & 3.4 \\
    Wikipedia & 3.8 & 3.1 \\
    StackExchange & 3.3 & 2.8 \\
    \bottomrule
    \end{tabular}%

\end{table}


\subsection{Graph and Flow Pipelines at the 3B Scale}
\label{app:pipelines}
The two pipelines compared in Section~\ref{sec:scaling} share the chunk-based representation but differ in more than conditioning. The graph pipeline uses $K=2{,}048$, node embeddings from the relational graph encoder combined with HashGrid features, family-specific decoding heads (Appendix~\ref{app:hashgrid}), and the loss in \eqref{eq:graph_loss}; its training set contains approximately 8--9M chunks. The \textsc{Flow} pipeline uses $K=16{,}384$, flat conditioning, the CVAE decoder (Appendix~\ref{app:cvae-details}), and the CVAE and flow-matching objectives; its training set contains approximately 1.1M chunks. Because these components change together, the comparison in Figure~\ref{fig:llama3b_loss} does not isolate the effect of conditioning.

\subsection{Generating Llama-3.2-3B Weights}
\label{app:llama3b}
At inference, \ours synthesizes a complete initialization for \texttt{meta-llama/Llama-3.2-3B} from its configuration alone.
\textbf{(1)}~The model is instantiated on \texttt{torch.device("meta")} (zero memory) to extract parameter names and shapes, yielding a graph with 28 layers, GQA projections (24 query and 8 KV heads), gate/up/down MLP, RMSNorm, and a tied embed/lm\_head, for a total of 1{,}476 tensor nodes.
\textbf{(2)}~Each tensor is split into $S=\lceil P/2{,}048\rceil$ chunks (approximately 1.5\,M in total).
\textbf{(3)}~Per-chunk conditioning $\mathbf{c}_i=[\mathbf{h}_i\|\mathbf{e}_i^{\text{meta}}\|\mathbf{p}_i\|\mathbf{g}_i]$ is decoded by the family-specific head.
\textbf{(4)}~Chunks are concatenated, trimmed, cast to \texttt{bfloat16}, and loaded for pre-training.
The full pipeline completes in under 60\,s on a single A100.

\subsection{Weight Generation with \textsc{Flow}}
\label{app:algorithm}
Algorithm~\ref{alg:generation} summarizes chunk-wise generation with \textsc{Flow}.

\begin{algorithm}[h]
\caption{\ours{}: Weight Generation with \textsc{Flow}}
\label{alg:generation}
\begin{algorithmic}[1]
\REQUIRE Architecture $\mathcal{A}$, encoder $\mathcal{E}_\phi$, flow $v_\theta$, decoder $p_\theta$
\ENSURE Initialized weights $\bm{W} = \{\bm{W}_\ell\}_{\ell=1}^L$
\FOR{layer $\ell = 1, \ldots, L$}
    \FOR{chunk $k = 1, \ldots, S_\ell$}
        \STATE $\bm{c}_{\ell,k} \gets \mathcal{E}_\phi(\mathbf{u}_{\ell,k})$
        \STATE $\bm{z}_0 \sim \mathcal{N}(\bm{0}, \bm{I})$
        \STATE $\bm{z}_1 \gets \textsc{ODESolve}(v_\theta, \bm{z}_0, \bm{c}_{\ell,k},\; t{:}\,0{\to}1)$
        \STATE $\bm{w}_{\ell,k} \sim p_\theta(\cdot \mid \bm{z}_1, \bm{c}_{\ell,k})$
    \ENDFOR
    \STATE $\bm{W}_\ell \gets \textsc{Reshape}\big([\bm{w}_{\ell,1};\ldots;\bm{w}_{\ell,S_\ell}]\big)$
\ENDFOR
\RETURN $\bm{W}$
\end{algorithmic}
\end{algorithm}

\section{Statistical Analysis of Pre-trained Weights}
\label{app:weight-stats}

\begin{figure}[htbp]
\vspace{-0.15in}
    \centering
    \begin{subfigure}[b]{0.48\textwidth}
        \centering
        \includegraphics[width=\textwidth]{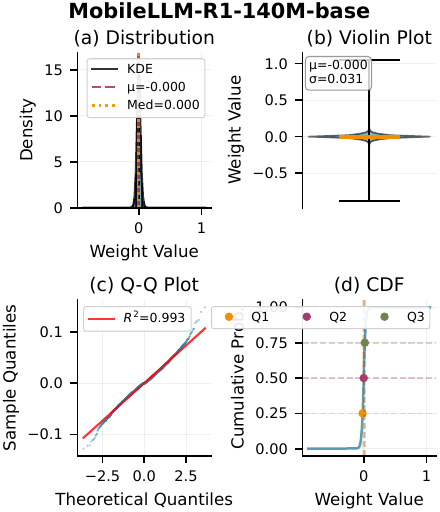}
        \caption{Analysis of MobileLLM-R1-140M-base}
        \label{fig:weights-hist}
    \end{subfigure}
    \begin{subfigure}[b]{0.48\textwidth}
        \centering
        \includegraphics[width=\textwidth]{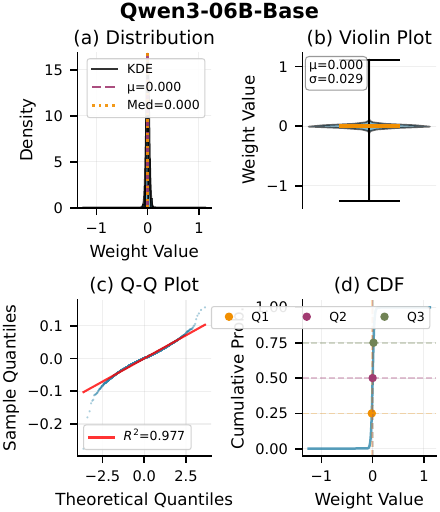}
        \caption{Analysis of Qwen3-0.6B-Base.t}
        \label{fig:weights-box}
    \end{subfigure}

    \caption{
    \textbf{Statistical profiling of weight parameters for MobileLLM-R1-140M and Qwen3-0.6B.}
    (a) KDE plots show zero-centred, highly concentrated weight distributions.
    (b) Violin plots highlight the narrow spread ($\sigma \approx 0.03$) and high kurtosis.
    (c) Q--Q plots exhibit strong linearity in the central region ($R^2 > 0.97$) but deviations at the extremes, indicating heavy-tailed behaviour and outlier weights.
    (d) CDF plots confirm the tight clustering of quartiles around zero with long, low-mass tails.
    }
    \label{fig:weights-distribution-row}
    \vspace{-0.15in}
\end{figure}

We analyze the distribution of weight tensors from all transformer blocks of four models in our zoo to characterize the structure that \ours must capture. Table~\ref{tab:weight_stats_dist} and Figure~\ref{fig:weights-distribution-row} summarize the results.

\begin{table}[t]
\centering
\caption{Weight–value distribution statistics per model.}
\label{tab:weight_stats_dist}
 \resizebox{1.0\columnwidth}{!}{
\begin{tabular}{lccccccccc}
\toprule
Model & Mean & Std & Median & Q1 & Q3 & Pos.\% & Neg.\% & Zero\% & Outliers\% \\
\midrule
MobileLLM-R1-140M & -2.0e-05 & 0.0305 & 0.0000 & -0.0175 & 0.0175 & 49.1 & 49.1 & 1.8 & 1.0 \\
MobileLLM-R1-360M &  2.2e-05 & 0.0318 & 0.0000 & -0.0194 & 0.0194 & 50.0 & 50.0 & 0.0 & 0.8 \\
Qwen-0.6B         &  6.0e-06 & 0.0288 & 0.0000 & -0.0170 & 0.0170 & 50.0 & 50.0 & 0.0 & 0.9 \\
Gemma-3-270M      & -2.8e-05 & 0.0342 & 0.0000 & -0.0171 & 0.0171 & 49.8 & 49.8 & 0.4 & 1.2 \\
\bottomrule
\end{tabular}
}

\end{table}

\paragraph{Symmetry and concentration.}
Across architectures, weights are sharply concentrated around zero and nearly symmetric, with means within $\pm 3\times10^{-5}$ and $\sigma\approx0.03$. The interquartile range is approximately $[-0.017,\,0.017]$, and positive and negative proportions are balanced at approximately 49--50\% each. Both MobileLLM ($\kappa=2.92$) and Qwen3 ($\kappa=2.53$) exhibit pronounced leptokurtosis.

\paragraph{Heavy tails and non-Gaussianity.}
Q--Q plots reveal a two-regime structure: the central mass is close to Gaussian ($R^2\approx0.99$), while the tails deviate systematically. For Qwen3, more than $1.1\times10^7$ parameters fall outside IQR-based fences; MobileLLM has more than $2\times10^6$ such outliers, reaching $|w|\approx1$. The log-density by sign shows approximately linear decay extending well beyond Gaussian support.

\paragraph{Cross-architecture invariance.}
These statistics remain stable from 140\,M to 0.6\,B parameters (Table~\ref{tab:weight_stats_dist}): the standard deviations, kurtosis profiles, and tail behaviour are nearly identical despite a $4\times$ difference in parameter count. This suggests that the statistical structure of pre-trained weights is governed more by shared training dynamics and normalization schemes than by model size. It motivates the design of \ours: a single conditional flow that synthesizes the observed zero-centred, heavy-tailed distribution, capturing both the concentrated Gaussian-like core and the rare but functionally important outliers that standard random initialization cannot produce.


\clearpage

\section{Additional Experiments}
\label{app:rebuttal}

This appendix gives the settings and full results of the experiments summarized in Section~\ref{sec:experiments}.

\subsection{GPT-2 Size Transfer against LoGAH}
\label{app:rebuttal-logah}

\paragraph{Setting.} We compare \ours with random initialization and LoGAH-T/S~\citep{zhou2024logah} in our settings, reimplemented in JAX and trained on TPU. The zoo, built from the GPT-2 architecture space defined by LoGAH, contains 81 GPT-2-style architectures with 7.7--28.4M parameters, 3--9 layers, hidden widths 72--256, and eight attention heads, all trained on WikiText-103; 73 architectures are used for generator training and eight for monitoring. The targets are GPT-2 Small, Medium, and Large; the smallest (124M) is about 4.4$\times$ larger than the largest zoo model. All methods use the same 100-epoch WikiText-2 fine-tuning schedule, and we report test perplexity at the checkpoint selected by validation perplexity.

\begin{table}[h]

\centering
\caption{GPT-2 size transfer. Test perplexity ($\downarrow$), mean $\pm$ SD over two fine-tuning seeds.}
\label{tab:app-logah}
\small
\begin{tabular}{lccc}
\toprule
Initialization & Small, 124M & Medium, 355M & Large, 774M \\
\midrule
Random   & 644.2 $\pm$ 2.1 & 779.0 $\pm$ 4.5 & 808.7 $\pm$ 4.6 \\
LoGAH-T  & 552.2 $\pm$ 0.1 & 471.2 $\pm$ 3.5 & 454.3 $\pm$ 2.8 \\
LoGAH-S  & 513.3 $\pm$ 0.7 & 479.2 $\pm$ 1.6 & 466.2 $\pm$ 2.4 \\
\ours \textsc{Mapper} & \textbf{131.0 $\pm$ 1.0} & \textbf{120.8 $\pm$ 1.1} & \textbf{115.8 $\pm$ 0.4} \\
\ours \textsc{Flow}   & 138.1 $\pm$ 0.3 & 122.0 $\pm$ 1.9 & 119.9 $\pm$ 0.3 \\
\bottomrule
\end{tabular}
\end{table}

\paragraph{Caveats.} \ours benefits from additional WikiText-103 zoo supervision, and LoGAH is run in our settings, so this is not a data- or compute-matched comparison. Checkpoint selection matters: \ours \textsc{Mapper} reaches 115.8 on GPT-2 Large at its selected checkpoint and 161.8 at epoch 100, because longer training on this small corpus overfits.

\subsection{Llama Size Transfer from a Small Zoo}
\label{app:rebuttal-llama}

The zoo, built from the Llama architecture space proposed by LoGAH, contains 59 Llama-style models with 8.4--27.6M parameters, 3--9 layers, and hidden widths 64--192, each trained for approximately 100M token positions by repeating the WikiText-2 training split; all 59 train the generator. A graph-conditioned CVAE with a frozen decoder supports two latent generators, a deterministic mapper and a flow model. They initialize unseen targets of 139.7M, 1.236B, and 3.213B parameters, up to 116.5$\times$ larger than the largest source model, from the target configuration only. Every target parameter is then trained for 100 epochs on WikiText-2. Figure~\ref{fig:size-transfer}(b) and Table~\ref{tab:app-llama} report test perplexity at validation-selected checkpoints (single seed). Random initialization and \textsc{Mapper} use peak learning rate $3{\times}10^{-6}$; \textsc{Flow} uses $10^{-5}$, $6{\times}10^{-6}$, and $3{\times}10^{-6}$ for the three sizes, so its gains on the two smaller targets combine initialization and learning-rate changes. The \textsc{Mapper}--\textsc{Flow} difference at 3B is negligible. This is within-family size transfer, neither a Llama LoGAH comparison nor a family-holdout test, and absolute perplexities are not comparable across the GPT-2 and Llama tokenizers.

\begin{table}[h]
\centering
\caption{Llama size transfer. Test perplexity ($\downarrow$) at the validation-selected checkpoint, single seed.}
\label{tab:app-llama}
\small
\begin{tabular}{lccc}
\toprule
Initialization & 139.7M & 1.236B & 3.213B \\
\midrule
Random              & 661.64 & 414.68 & 547.99 \\
\ours \textsc{Mapper} & 365.26 & 286.48 & 259.85 \\
\ours \textsc{Flow}   & \textbf{274.08} & \textbf{252.32} & \textbf{259.70} \\
\bottomrule
\end{tabular}
\end{table}

\subsection{Robotic Policies on the NNiT Zoo}
\label{app:rebuttal-nnit}

We use the NNiT pretrained zoo~\citep{kim2026nnit}, which covers 81 architectures across three ManiSkill tasks (Table~\ref{tab:app-nnit-zoo}). Eight architectures with 1,928--10,040 parameters are held out and never used during generator training. We train 32 generator checkpoints: four weight representations (non-pooled layer chunks, layer-pooled, graph, whole-architecture) $\times$ two generators (latent flow, deterministic configuration-to-latent mapping) $\times$ four training settings (Pick, Push, Stack, and joint task-conditioned training on all three zoos). All generators use frozen pretrained autoencoders. The best setting is a shared layer-pooled mapper; Table~\ref{tab:app-nnit} reports its success rates without fine-tuning (Figure~\ref{fig:learned-gen}a). Our local NNiT reproduction underperforms the published implementation, and published top-10 scores are not directly comparable to our all-policy averages.

\begin{table}[h]
\centering
\caption{Success rate (\%) of generated policies on the eight held-out NNiT architectures, without fine-tuning.}
\label{tab:app-nnit}
\small
\begin{tabular}{lccc}
\toprule
Method & Pick & Push & Stack \\
\midrule
NNiT (local), avg.       & 16.95 & 78.80 & 2.60 \\
\ours, avg.              & \textbf{99.55} & \textbf{99.40} & \textbf{79.90} \\
\midrule
NNiT (published), top-10 & 99 & 100 & 86 \\
\ours, top-10            & \textbf{100} & \textbf{100} & \textbf{95.80} \\
\bottomrule
\end{tabular}
\end{table}

\begin{table}[h]

\centering
\caption{NNiT zoo used for the robotic-policy experiment.}
\label{tab:app-nnit-zoo}
\small
\begin{tabular}{lccc}
\toprule
Task & Policies & Policies / arch. & Params / policy \\
\midrule
PickCube-v1       & 6,400 & 100    & 2,568--15,752 \\
PushCube-v1       & 6,400 & 100    & 2,456--15,304 \\
StackCubeEasy-v1  & 5,272 & 34--100 & 2,664--16,136 \\
\bottomrule
\end{tabular}
\end{table}

\subsection{Prompt-Conditioned LoRA Generation against DnD}
\label{app:rebuttal-dnd}

\paragraph{Representation.} One sample contains all LoRA $A$/$B$ factors across all layers and target projections (q, k, v, o, gate, up, down): 4,399,104 parameters for Qwen2.5-0.5B and 18,464,768 for Qwen2.5-1.5B. Factors are normalized and tiled into $16{\times}128$ patches; each patch becomes one latent token of 2,050 coordinates (2,048 weights and two normalization statistics), giving $4{,}296{\times}2{,}050$ and $9{,}016{\times}2{,}050$ latents for the two backbones.

\paragraph{Generators.} A single CVAE (441M parameters) shared by both backbones maps adapters to and from this latent space; it is a full-width residual encoder without a dimensional bottleneck and is frozen during generator training. The generators use four transformer blocks with width 2,304 and 18 heads. Self-attention runs over every adapter patch, with layer, projection, factor, and position metadata identifying the architecture; cross-attention reads token-level MiniLM-L12-v2 embeddings of the task prompts. \textsc{Mapper} (574M) predicts the adapter latent from the condition latent in one forward pass; \textsc{Flow} (584M) transports the condition latent to the adapter latent with 32 integration steps. Both are trained jointly on all domains and both backbones for 20,000 updates.

\begin{table}[h]

\centering
\caption{Source adapter corpus for the DnD comparison. ARC-Challenge, GSM8K, and HumanEval are excluded from generator training.}
\label{tab:app-dnd-data}
\small
\begin{tabular}{llcccc}
\toprule
Domain & Backbone & Tasks & Checkpoints & Rank $r$ & $\alpha$ \\
\midrule
Commonsense & Qwen2.5-0.5B-Instruct & 6 & 610 & 8 & 16 \\
Mathematics & Qwen2.5-1.5B-Instruct & 6 & 649 & 16 & 32 \\
Coding      & Qwen2.5-1.5B-Instruct & 7 & 711 & 16 & 32 \\
\midrule
Total & & 19 & 1,970 & & \\
\bottomrule
\end{tabular}
\end{table}

\paragraph{Baseline.} DnD~\citep{liang2025dnd} trains a separate generator per domain and backbone, so we use its three released generators (commonsense on Qwen2.5-0.5B, math and coding on Qwen2.5-1.5B), run locally with the same base model, tokenizer, rank and scaling, target-task prompt indices, and scorer as \ours. Every \ours result comes from one generator trained once on all 19 tasks and both backbones, with the backbone supplied only as a conditioning input.

\paragraph{Update coefficient.} A generated adapter with rank $r$ and scaling $\alpha$ is applied as $W' = W_{\text{base}} + c\,\tfrac{\alpha}{r} BA$. We use $c{=}1$, the standard LoRA update, for ARC-Challenge and GSM8K, and $c{=}{-}3$ for HumanEval, selected on HumanEval with two \textsc{Mapper} adapters and transferred unchanged to \textsc{Flow}; no generator or backbone is retrained. DnD adapters are applied as released. Because $c{=}{-}3$ is tuned on HumanEval itself, those rows are calibrated results.

\begin{table}[h]

\centering
\caption{Held-out tasks (\%). Mean $\pm$ population SD over 10 generated adapters per method and task, each from a different conditioning prompt batch (not 10 independently trained generators). HumanEval pass@$k$ uses $n{=}20$ samples per problem, $\text{pass@}k = 1-\binom{n-m}{k}/\binom{n}{k}$ averaged over 164 problems and 10 adapters, without syntax cleanup.}
\label{tab:app-dnd}
\small
\setlength{\tabcolsep}{2.5pt}
\begin{tabular}{lccccccc}
\toprule
Method & $c$ & ARC-c & GSM8K & HE pass@1 & HE pass@5 & HE pass@10 \\
\midrule
DnD & -- & 40.85 $\pm$ 6.44 & 62.53 $\pm$ 1.66 & 26.93 $\pm$ 3.76 & 48.49 $\pm$ 5.33 & 56.71 $\pm$ 5.47 \\
\midrule
\ours \textsc{Mapper} & $+1$ & 50.12 $\pm$ 1.34 & 62.82 $\pm$ 1.62 & 11.43 $\pm$ 0.68 & 21.72 $\pm$ 1.46 & 27.58 $\pm$ 2.01 \\
\ours \textsc{Mapper} & $-3$ & -- & -- & 24.89 $\pm$ 3.73 & 48.72 $\pm$ 4.60 & 58.20 $\pm$ 4.37 \\
\ours \textsc{Flow} & $+1$ & 50.37 $\pm$ 1.24 & 63.57 $\pm$ 1.55 & 11.59 $\pm$ 0.69 & 22.12 $\pm$ 1.69 & 27.92 $\pm$ 2.34 \\
\ours \textsc{Flow} & $-3$ & -- & -- & 25.89 $\pm$ 3.28 & 49.79 $\pm$ 3.77 & 58.55 $\pm$ 3.65 \\
\bottomrule
\end{tabular}
\end{table}

On ARC-Challenge, both variants improve over DnD by more than 9 points (+9.27 \textsc{Mapper}, +9.51 \textsc{Flow}) with lower variance across adapters. GSM8K differences are small (+0.29, +1.04) and we do not claim significance. On HumanEval, changing $c$ from $+1$ to $-3$ raises pass@1 by 13.46 (\textsc{Mapper}) and 14.30 (\textsc{Flow}) points; at $c{=}{-}3$, pass@1 remains 2.05 and 1.04 points below DnD, while pass@5 and pass@10 are higher for both variants.

\subsection{Task Conditioning and Statistics Controls for LoRA Adapters}
\label{app:rebuttal-lora}

\paragraph{Task identification.} For each of the 330 generated adapters and each generator variant, we compare the generated weight update with all ground-truth task adapters of the same backbone (Table~\ref{tab:app-taskid}). Chance-level identification is 6.67\% (1/15).

\begin{table}[h]

\centering
\caption{Weight-space task identification of generated LoRA adapters.}
\label{tab:app-taskid}
\small
\begin{tabular}{lccc}
\toprule
Generator & Closest original has correct task & Cosine (correct) & Cosine (closest wrong) \\
\midrule
Chunk \textsc{Mapper}   & 329 / 330 (99.70\%) & 0.836 & 0.464 \\
Graph-based mapping     & 329 / 330 (99.70\%) & 0.828 & 0.471 \\
Chunk \textsc{Flow}     & 329 / 330 (99.70\%) & 0.830 & 0.468 \\
\bottomrule
\end{tabular}
\end{table}

\paragraph{Task swap.} Table~\ref{tab:app-taskswap} evaluates adapters from one generator on HellaSwag (backbone: Qwen3-0.6B) under different task conditions.

\begin{table}[h]

\centering
\caption{Task-swap check, HellaSwag accuracy (\%).}
\label{tab:app-taskswap}
\small
\begin{tabular}{lc}
\toprule
Adapter & Accuracy \\
\midrule
No adapter (base model)                      & 24.22 \\
\textsc{Mapper} conditioned on HellaSwag     & 50.09 \\
Same generator conditioned on ARC            & 40.62 \\
Same generator conditioned on PIQA           & 39.84 \\
Shuffled HellaSwag-generated weights         & 21.88 \\
Original trained HellaSwag adapter           & 54.69 \\
\bottomrule
\end{tabular}
\end{table}

\paragraph{Sampled adapters on held-out splits.} Table~\ref{tab:app-sampled} compares ground-truth adapters with adapters sampled from the task- and architecture-conditioned \textsc{Flow} on full held-out test or validation splits, without fine-tuning (mean over three sampling seeds). Sampled adapters are within $-0.08$ to $+1.39$ points of the originals on ARC-Challenge and PIQA for all three backbones and trail on HellaSwag by 2.18--12.38 points, so sampling fidelity varies by task. Because the TPU server of the main LoRA experiments was unavailable, this analysis was reproduced from scratch on a GPU server; its values therefore differ from Table~\ref{tab:lora_indist}, which reports the original TPU runs.

\begin{table}[h]

\centering
\caption{Original vs.\ \textsc{Flow}-sampled adapters (\%), reproduced from scratch on a GPU server (see text); Table~\ref{tab:lora_indist} reports the original TPU runs.}
\label{tab:app-sampled}
\small
\begin{tabular}{llcc}
\toprule
Model & Task & Original & \textsc{Flow} sampled \\
\midrule
Qwen3-0.6B   & HellaSwag     & 55.19 & 47.83 \\
Qwen3-0.6B   & ARC-Challenge & 53.50 & 54.89 \\
Qwen3-0.6B   & PIQA          & 64.91 & 65.36 \\
SmolLM2-1.7B & HellaSwag     & 60.71 & 48.33 \\
SmolLM2-1.7B & ARC-Challenge & 54.61 & 55.97 \\
SmolLM2-1.7B & PIQA          & 71.82 & 71.98 \\
Qwen3-14B    & HellaSwag     & 93.26 & 91.08 \\
Qwen3-14B    & ARC-Challenge & 92.15 & 92.43 \\
Qwen3-14B    & PIQA          & 89.72 & 89.64 \\
\bottomrule
\end{tabular}
\end{table}

\paragraph{Statistics-preserving controls.} On Qwen3-0.6B and Qwen3-14B with ARC-Challenge and PIQA, we fix the backbone, adapter rank, scaling, target modules, prompts, and evaluation splits (rank $r{=}8$; 1,172 ARC-Challenge test questions; 1,838 PIQA validation questions), and evaluate adapters zero-shot over seeds 11, 42, and 123. Three controls are built from each ground-truth adapter: (i) a source-statistics-matched Gaussian, where each $A$ and $B$ tensor is sampled independently and rescaled to the source tensor's mean and population SD; (ii) a within-tensor entry shuffle, which preserves each tensor's marginal distribution and breaks coordinate correspondence; and (iii) a norm- and spectrum-preserving shuffle, which permutes the input columns of $A$ and output rows of $B$ and preserves marginals, the Frobenius norm, and the singular spectrum of the update, changing only its alignment with the frozen backbone.

\begin{table}[h]

\centering
\caption{Zero-shot accuracy (\%) of \textsc{Flow} and statistics-preserving controls; mean $\pm$ sample SD over three seeds. Base and Original are deterministic references.}
\label{tab:app-controls}
\small
\setlength{\tabcolsep}{2.5pt}
\begin{tabular}{lcccccc}
\toprule
Model / Task & Base & Original & \textsc{Flow} & Gaussian & Entry shuffle & Norm/spectrum \\
\midrule
Qwen3-0.6B / ARC-c & 32.85 & 53.50 & 54.89 $\pm$ 0.38 & 33.22 $\pm$ 0.39 & 32.65 $\pm$ 0.38 & 33.05 $\pm$ 0.26 \\
Qwen3-0.6B / PIQA  & 62.40 & 64.91 & 65.36 $\pm$ 0.41 & 62.66 $\pm$ 0.22 & 62.53 $\pm$ 0.25 & 62.88 $\pm$ 0.14 \\
Qwen3-14B / ARC-c  & 46.76 & 92.15 & 92.43 $\pm$ 0.10 & 46.67 $\pm$ 0.15 & 46.81 $\pm$ 0.26 & 46.70 $\pm$ 0.13 \\
Qwen3-14B / PIQA   & 81.66 & 89.72 & 89.64 $\pm$ 0.06 & 81.90 $\pm$ 0.23 & 81.88 $\pm$ 0.22 & 81.77 $\pm$ 0.09 \\
\bottomrule
\end{tabular}
\end{table}

\begin{table}[h]

\centering
\caption{Paired gain of \textsc{Flow} over each control (points), with 95\% question-paired bootstrap intervals; question-level correctness is averaged over the three seeds before resampling. Exploratory, unadjusted for multiple comparisons.}
\label{tab:app-gain}
\small
\setlength{\tabcolsep}{3pt}
\begin{tabular}{lccc}
\toprule
Model / Task & vs.\ Gaussian & vs.\ Entry shuffle & vs.\ Norm/spectrum \\
\midrule
Qwen3-0.6B / ARC-c & +21.67 [+18.52, +24.94] & +22.24 [+19.14, +25.37] & +21.84 [+18.49, +25.09] \\
Qwen3-0.6B / PIQA  & +2.70 [+0.58, +4.86]    & +2.83 [+0.67, +4.97]    & +2.48 [+0.31, +4.64] \\
Qwen3-14B / ARC-c  & +45.76 [+42.69, +48.78] & +45.62 [+42.49, +48.63] & +45.73 [+42.66, +48.75] \\
Qwen3-14B / PIQA   & +7.74 [+6.15, +9.41]    & +7.76 [+6.15, +9.38]    & +7.87 [+6.27, +9.49] \\
\bottomrule
\end{tabular}
\end{table}

\begin{table}[h]

\centering
\caption{Distributional and structural alignment of \textsc{Flow} adapters, per q/v adapter tensor with equal weight per tensor and seed. $W_1$: empirical Wasserstein-1 distance normalized by the source tensor's SD.}
\label{tab:app-align}
\small
\setlength{\tabcolsep}{4pt}
\begin{tabular}{lccccc}
\toprule
Model / Task & $A$ SD / src & $B$ SD / src & $W_1(A)$ & $W_1(B)$ & Update cosine \\
\midrule
Qwen3-0.6B / ARC-c & 0.971 & 0.828 & 0.029 & 0.165 & 0.856 \\
Qwen3-0.6B / PIQA  & 0.976 & 0.773 & 0.025 & 0.198 & 0.790 \\
Qwen3-14B / ARC-c  & 0.974 & 0.863 & 0.028 & 0.139 & 0.897 \\
Qwen3-14B / PIQA   & 0.978 & 0.816 & 0.024 & 0.174 & 0.816 \\
\bottomrule
\end{tabular}
\end{table}

In all four settings, \textsc{Flow} outperforms all three controls, by 2.48--45.76 points with all 95\% bootstrap intervals excluding zero (Table~\ref{tab:app-gain}), while the controls remain at base-model accuracy. The controls match the source moments, marginals, norms, and spectra more closely than \textsc{Flow} (Table~\ref{tab:app-align}), yet recover no task capability. The gains therefore come from coordinate-aligned structure relative to the frozen backbone; this does not imply exact recovery of the full weight distribution.

\subsection{MobileLLM Family Holdout with a Fixed Pipeline}
\label{app:rebuttal-mobilellm}

The source zoo comprises SmolLM2-135M, SmolLM2-360M, and Qwen3-0.6B-Base (about 135M--600M parameters, 28--32 layers, widths 576--1024, 9--16 attention heads); all MobileLLM checkpoints are excluded from generator training. The target, MobileLLM-R1-140M-base (15 layers, width 576), differs from the sources in query/key normalization, rotary embedding layout, and tokenizer. All variants share the trained generator, graph conditioning, canonical weight representation, and rank-64 coordinate decoder. Targets are pretrained for 1B tokens on SlimPajama-6B under an identical optimization schedule.

\begin{table}[h]

\centering
\caption{Held-out MobileLLM-R1-140M-base, mean $\pm$ SD over three target-training seeds. Downstream accuracy (mean) averages eight tasks.}
\label{tab:app-mobilellm}
\small
\begin{tabular}{lcc}
\toprule
Initialization & Final test CE ($\downarrow$) & Downstream acc.\ ($\uparrow$) \\
\midrule
Random                               & 3.717 $\pm$ 0.004 & 40.48 \\
\ours \textsc{Mapper}                  & 3.889 $\pm$ 0.122 & 39.28 \\
\ours \textsc{Flow}                    & 3.680 $\pm$ 0.004 & 42.28 \\
\ours \textsc{Mapper} (partial)        & 3.626 $\pm$ 0.004 & 43.13 \\
Closest-source weight copy           & \textbf{3.490 $\pm$ 0.001} & \textbf{45.21} \\
\bottomrule
\end{tabular}
\end{table}

 \ours \textsc{Flow} transfers positively to the excluded family, unmodified \textsc{Mapper} does not, the partial \textsc{Mapper} variant by leaving some layers random normalized alternatively  improves further (3.626, 43.13\%); ablations indicate that a substantial part of the \ours gain comes from the generated embeddings.

\subsection{Fixed-Architecture Comparison with RPG}
\label{app:rebuttal-rpg}

We follow the rank-4 LLaMA-7B DoRA setting of RPG's Table~3~\citep{wang2025rpg}, with the same 50 source checkpoints from a single Commonsense-170K fine-tuning trajectory. RPG generates normalized parameter chunks with a diffusion denoiser over recurrent Mamba features of tensor and chunk positions and checkpoint identity. \ours encodes complete adapters with a full-width CVAE, models graph connections across factors, modules, and layers, and generates structured latents with rectified flow, decoding the rank-4 factors and DoRA magnitudes. Because all source checkpoints share one architecture and corpus, a task label cannot distinguish them, so we evaluate three conditioning modes: architecture metadata only (structure), metadata plus an RPG-style checkpoint-index embedding (checkpoint ID), and metadata plus the normalized trajectory position with sine/cosine features (progress). The checkpoint index is fixed before evaluation to match RPG's sampled checkpoint.

\begin{table}[h]

\centering
\caption{RPG comparison, zero-shot accuracy (\%) on 21,152 examples over seven benchmarks, with identical prompts, decoding, and scoring.}
\label{tab:app-rpg}
\small
\setlength{\tabcolsep}{3pt}
\begin{tabular}{lcccccccc}
\toprule
Method & BoolQ & PIQA & SIQA & HellaS. & ARC-E & ARC-C & OBQA & Mean \\
\midrule
Original adapter        & 68.84 & 81.18 & 78.61 & 84.51 & 80.98 & 64.33 & 78.00 & 76.63 \\
RPG + BN calibration    & 68.78 & 81.39 & 78.05 & 85.06 & 80.72 & 63.91 & 78.00 & 76.56 \\
Source-mean control     & 68.75 & 81.34 & 78.40 & 84.88 & 80.72 & 64.08 & 78.40 & 76.65 \\
CVAE reconstruction     & 68.87 & 81.34 & 78.56 & 84.32 & 80.98 & 64.16 & 78.60 & 76.69 \\
\ours structure \textsc{Flow}     & 68.65 & 81.23 & 78.45 & 85.02 & 80.81 & 63.91 & 78.00 & 76.58 \\
\ours checkpoint-ID \textsc{Flow} & 68.44 & 81.12 & 78.20 & 84.88 & 80.77 & 64.08 & 77.60 & 76.44 \\
\ours progress \textsc{Flow}      & 68.62 & 81.28 & 78.51 & 84.97 & 80.81 & 63.91 & 78.40 & 76.64 \\
\ours \textsc{Mapper}             & 68.47 & 81.18 & 78.30 & 84.91 & 80.89 & 64.08 & 78.20 & 76.58 \\
\bottomrule
\end{tabular}
\end{table}

\begin{table}[h]

\centering
\caption{Generator training time in the RPG setting (TPU v6e, excluding source-zoo creation). Wall-clock times reflect different schedules (20,000 flow updates vs.\ 80,001 RPG updates), not a matched-budget speedup.}
\label{tab:app-rpg-cost}
\small
\begin{tabular}{lccc}
\toprule
Method & CVAE training & Generator training & Total \\
\midrule
Rank-4 RPG          & --              & $\approx$22 h 31 min & $\approx$22 h 31 min \\
CVAE + \textsc{Mapper} & 7 min 38 s   & 3 h 31 min           & 3 h 38 min \\
CVAE + \textsc{Flow}   & 7 min 38 s   & 3 h 8 min            & 3 h 15 min \\
\bottomrule
\end{tabular}
\end{table}

RPG required post-hoc BatchNorm recalibration on source weights. \ours progress \textsc{Flow} reaches parity with RPG and the original adapter with about 33$\times$ fewer generator parameters (28.61M vs.\ 950.81M), but neither method outperforms the source-mean control, and single-seed differences do not establish superiority. Single-architecture trajectory benchmarks therefore do not test cross-architecture or cross-task transfer. We did not run p-diff~\citep{wang2024pdiff}, which RPG extends.

\paragraph{Generator cost in the full-model experiments.} Training \textsc{Mapper} takes about 2--3 hours and \textsc{Flow} about 4--6 hours on TPU v6e; this is a one-time cost, as one generator initializes multiple targets. Generating a checkpoint takes 3--5 minutes with \textsc{Flow} and under 60 s for Llama-3.2-3B with the graph pipeline (Appendix~\ref{app:protocols}).

\subsection{Training Loss and Per-Benchmark Results for Figure~\ref{fig:dclm-pretrain}}
\label{app:rebuttal-fig8}

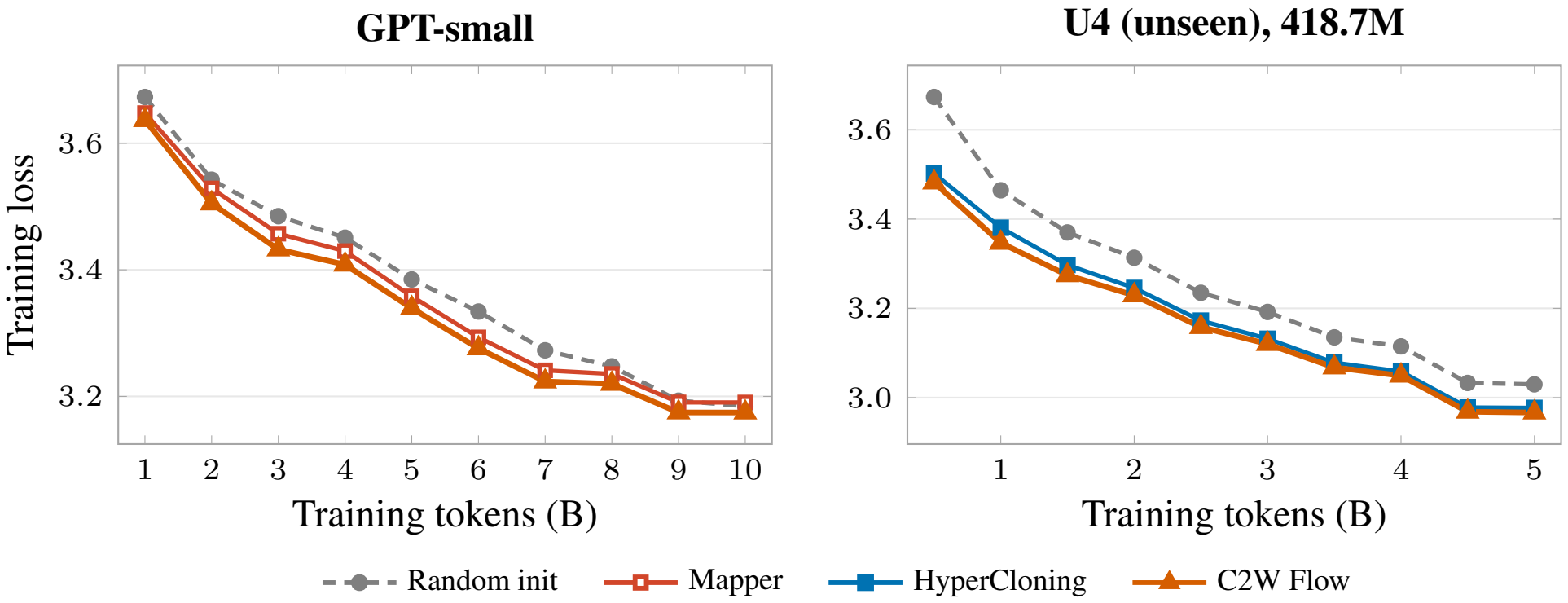
\begin{figure}[h]
\centering
\begin{tikzpicture}
\begin{groupplot}[
  group style={group size=2 by 1, horizontal sep=1.1cm},
  rebbase, width=0.38\textwidth, height=0.22\textwidth,
  xlabel={Training tokens (B)},
  yticklabel style={/pgf/number format/.cd, fixed, fixed zerofill, precision=1},
  legend style={font=\scriptsize, draw=none, fill=none, legend columns=4,
    /tikz/every even column/.append style={column sep=8pt}},
  legend image post style={line width=1.1pt},
]
\nextgroupplot[title={GPT-small}, ylabel={Training loss}, xmin=0.6, xmax=10.4, xtick={1,...,10}, legend to name=lossleg]
\addplot[dclmrand] table[x=tok, y=random] {\gptsmallloss}; \addlegendentry{Random init}
\addplot[mapc, line width=1pt, mark=square*, mark size=1.3pt, mark options={fill=white}] table[x=tok, y=mapper] {\gptsmallloss}; \addlegendentry{Mapper}
\addlegendimage{dclmcomp}\addlegendentry{HyperCloning}
\addplot[dclmours] table[x=tok, y=flow] {\gptsmallloss}; \addlegendentry{\ours Flow}
\nextgroupplot[title={U4 (unseen), 418.7M}, xmin=0.3, xmax=5.2, xtick={1,...,5}]
\addplot[dclmrand] table[x=tok, y=random] {\uloss};
\addplot[dclmcomp] table[x=tok, y=hyper]  {\uloss};
\addplot[dclmours] table[x=tok, y=flow]   {\uloss};
\end{groupplot}
\node[anchor=north] at ($(group c1r1.south east)!0.5!(group c2r1.south west)+(0,-0.75cm)$) {\pgfplotslegendfromname{lossleg}};
\end{tikzpicture}
\caption{Smoothed training loss for the runs of Figure~\ref{fig:dclm-pretrain} (average of the preceding 100 logged steps).}
\label{fig:app-loss}
\end{figure}

The recovered logs contain training loss, not validation loss; each value averages the preceding 100 logged steps. Figure~\ref{fig:app-loss} and Table~\ref{tab:app-final} show that the conclusions of Section~\ref{sec:pretrain-init} hold for training loss: on GPT-small, \textsc{Flow} stays below random initialization at all ten checkpoints but the margin is small at 10B tokens, and \textsc{Mapper} ends with a slightly higher loss than random initialization despite a slightly higher DCLM score, so fine-grained rankings near convergence can differ across metrics. On U4, \textsc{Flow} is below random initialization and HyperCloning at every checkpoint. Using these proxies, \textsc{Flow} on U4 surpasses the final DCLM score of random initialization at 2.0B tokens (40\% of the budget), and its training loss falls below the final loss of random initialization (3.0298) by 4.5B tokens; both generated initializations on GPT-small reach the final random-initialization DCLM score by 7B tokens (70\%). Across the 22 DCLM components, \textsc{Flow} improves over random initialization on 11, ties on 1, and trails on 10 for GPT-small, and improves on 18, ties on 1, and trails on 3 for U4.

\begin{table}[h]

\centering
\caption{Final checkpoints of Figure~\ref{fig:dclm-pretrain}: training loss, DCLM Core (chance-adjusted, 22 components), and raw accuracy (\%) on representative benchmarks.}
\label{tab:app-final}
\small
\setlength{\tabcolsep}{3.5pt}
\begin{tabular}{lccc|ccc}
\toprule
 & \multicolumn{3}{c|}{GPT-small, 10B tokens} & \multicolumn{3}{c}{U4, 5B tokens} \\
 & Random & \textsc{Mapper} & \textsc{Flow} & Random & HyperCl. & \textsc{Flow} \\
\midrule
Training loss ($\downarrow$) & 3.1845 & 3.1904 & \textbf{3.1745} & 3.0298 & 2.9770 & \textbf{2.9666} \\
DCLM Core ($\uparrow$)       & 0.0879 & 0.0884 & \textbf{0.0899} & 0.1108 & 0.1329 & \textbf{0.1370} \\
\midrule
HellaSwag (0-shot) & \textbf{30.97} & 30.73 & 30.92 & 34.32 & \textbf{36.06} & 35.76 \\
ARC-Easy           & 47.49 & 48.23 & \textbf{48.44} & 52.36 & 53.83 & \textbf{56.06} \\
ARC-Challenge      & 24.32 & 24.66 & \textbf{25.00} & 25.85 & 27.22 & \textbf{28.50} \\
PIQA               & \textbf{62.02} & 61.70 & 61.64 & 63.38 & \textbf{64.96} & 63.28 \\
OpenBookQA         & 29.80 & 30.40 & \textbf{31.20} & 31.60 & 31.40 & \textbf{32.60} \\
WinoGrande         & \textbf{51.20} & 50.91 & 50.12 & 51.30 & 50.75 & \textbf{52.01} \\
\bottomrule
\end{tabular}
\end{table}

\end{document}